\documentclass[10pt,twocolumn,letterpaper]{article}

\usepackage{cvpr}              
\definecolor{cvprblue}{rgb}{0.21,0.49,0.74}
\usepackage[pagebackref,breaklinks,colorlinks,allcolors=cvprblue]{hyperref}

\usepackage[T1]{fontenc}
\usepackage{microtype}
\usepackage{titletoc}

\usepackage{amsmath}
\usepackage{amsfonts}
\usepackage{nicefrac}

\usepackage{graphicx}
\usepackage{array}
\usepackage{multirow}
\usepackage{booktabs}
\usepackage{threeparttable}

\usepackage[table]{xcolor}

\definecolor{stcolor}{RGB}{242,242,242}
\definecolor{mtcolor}{RGB}{230,240,255}
\definecolor{stgray}{RGB}{160,160,160}

\usepackage{tikz}

\usepackage{enumitem}
\usepackage{placeins}

\usepackage{xspace}

\newcommand{\ourdataset}{LT-1652\xspace}

\def\confName{CVPR}
\def\confYear{2027}

\title{Rethinking Drone-View Geo-Localization under Long-Term Temporal Drift}
\author{
Tao Liu$^{1}$ \quad
Youwei Pang$^{2}$ \quad
Jiaming Zuo$^{3}$ \quad
Kan Ren$^{1}$ \quad
Xiaoqi Zhao$^{2}$\\[3pt]
$^{1}$School of Electronic and Optical Engineering,
Nanjing University of Science and Technology\\
$^{2}$College of Computing and Data Science,
Nanyang Technological University\\
$^{3}$X3000 Inspection Co., Ltd\\[3pt]
{\tt\small
liutao23@njust.edu.cn,\;
youwei.pang@ntu.edu.sg,\;
klaus@3000gy.com}\\
{\tt\small
k.ren@njust.edu.cn,\;
xiaoqi.zhao@ntu.edu.sg}
}
\begin{document}
\maketitle
\begin{abstract}
Existing drone-view localization methods and benchmarks are primarily developed under single-temporal settings, implicitly assuming that each location is represented by a single contemporary satellite observation. In practice, however, satellite imagery may span years or decades, introducing substantial appearance changes that weaken cross-view correspondences. Motivated by this limitation, we rethink drone-view localization from a long-term temporal perspective. To study this problem systematically, we construct a multi-temporal extension of University-1652, termed \textbf{\ourdataset}, by collecting historical satellite imagery from 1995 to 2025, yielding 53,637 images across 1,649 locations.
The benchmark preserves the location-level retrieval formulation and split assignments of retained locations, supporting evaluation with both multi-temporal galleries and individual historical references. Based on this benchmark, we propose \textbf{AGKD}, an \textbf{A}symmetric \textbf{G}eometric \textbf{K}nowledge \textbf{D}istillation framework for long-term multi-temporal cross-view localization. AGKD distills geometric correspondence cues obtained offline to guide drone-to-satellite ranking, while employing complementary identity-based supervision to enhance satellite-to-drone retrieval. Without bells and whistles, AGKD substantially outperforms representative baselines on \ourdataset. Moreover, training with multi-temporal imagery consistently enhances cross-domain generalization on real-world evaluation datasets. Our code and dataset will be publicly released at https://github.com/liutao23/LT-1652.
\end{abstract}    
\section{Introduction}
\label{sec:intro}

Drone-view geo-localization aims to determine the geographic location of a drone-view query image by matching it against georeferenced satellite images, supporting applications such as search and rescue, disaster monitoring, and autonomous navigation in GPS-denied or unreliable environments~\cite{deuser2023sample4geo,zhang2024geodtr+,ju2025video2bev,ji2025mmgeo,liu2025object}. With the introduction of benchmark datasets such as University-1652~\cite{zheng2020university} and the rapid progress of deep representation learning~\cite{wu2024camp,xiao2025vg}, drone-view retrieval has achieved strong performance on standard benchmarks~\cite{sun2025cgsi,zhou2025jrn}.
Early approaches focus on part-based matching, local pattern modeling, and region alignment to reduce the cross-view discrepancy between drone and satellite images~\cite{sun2019learning,wang2021each,dai2021transformer}.
More recent methods further enhance robustness through improved sampling strategies, adaptive feature extraction, multi-modal cues, and environment-aware modeling~\cite{chen2025limited,2024MFRGN,sun2025cgsi}.
These advances demonstrate that learning discriminative local-to-global representations is critical for cross-view geo-localization.

\begin{figure*}[t]
  \centering
  \includegraphics[width=0.94\linewidth]{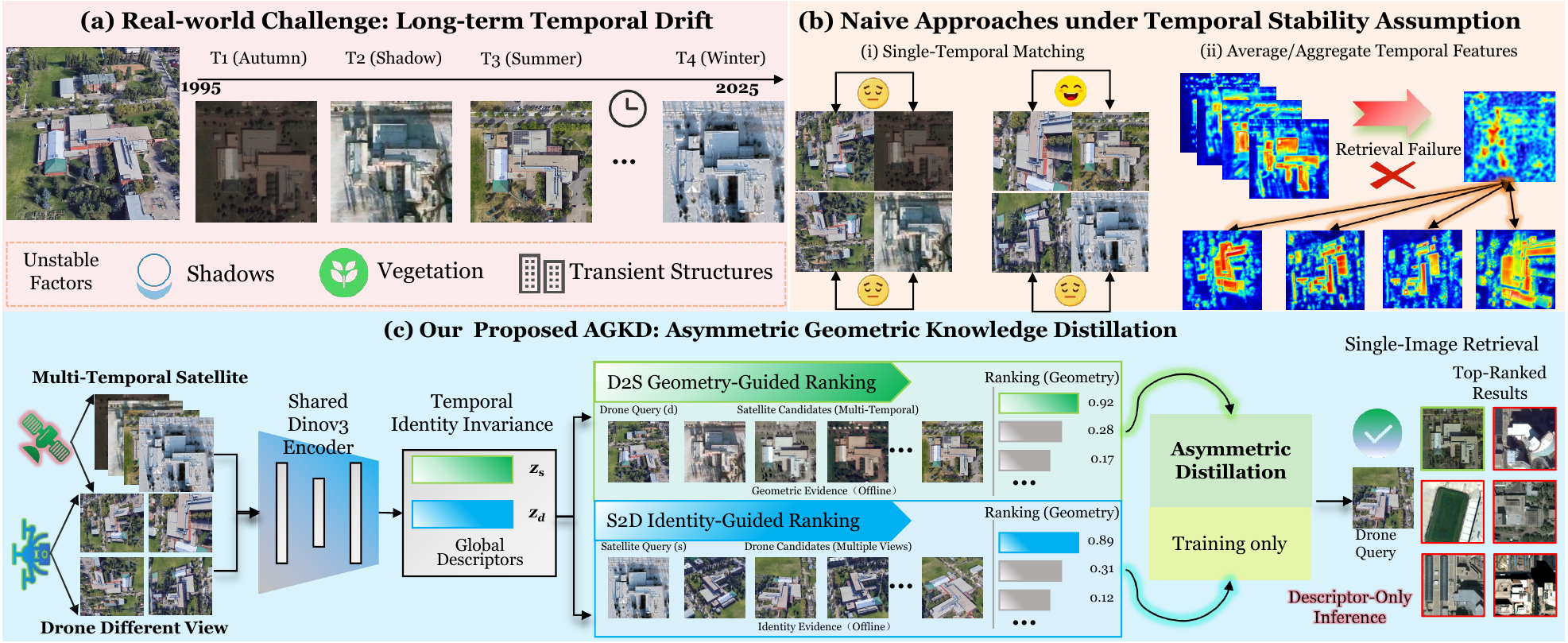}
  \setlength{\abovecaptionskip}{0pt}
  \caption{Existing single-temporal paradigms vs. our AGKD under long-term temporal drift.}
  \label{fig:motivation}
  \vspace{-5.5mm}
\end{figure*}
However, most existing methods and benchmarks are developed under a simplified single-temporal or weak temporal-variation assumption. In real-world deployment, satellite observations of the same location may span years or even decades, during which the scene can undergo substantial appearance drift caused by illumination change, seasonal variation, vegetation growth, or urban development, as illustrated in Fig.~\ref{fig:motivation}(a).
Under such long-term temporal evolution, the challenge is no longer limited to bridging the cross-view gap between drone and satellite views. Instead, the model must learn temporally discriminative location representations while maintaining reliable cross-view matching.

As shown in Fig.~\ref{fig:motivation}(b), conventional single-temporal retrieval does not explicitly account for variations among historical satellite observations of the same location. Under temporal appearance drift, some observations may preserve reliable cross-view correspondences, while others become difficult to match due to changes in scene appearance or structure. Most approaches implicitly assume temporally stable satellite appearance and treat observations from different timestamps independently~\cite{ma2023mtgl40,yan2024iml,deuser2025temporal,ye2025exploring}. Treating all same-location observations uniformly provides identity-level supervision but does not capture their different levels of geometric consistency. This motivates transferring observation-specific geometric preferences into global representation learning, while retaining efficient descriptor-only retrieval at inference time.

In this work, we revisit drone-view localization from a long-term multi-temporal perspective. First, we introduce \textbf{LT-1652}, a multi-temporal extension of University-1652 featuring historical satellite imagery from 1995 to 2025 under a unified alignment and cropping protocol. LT-1652 preserves the original retrieval formulation and data splits while introducing realistic long-term appearance variations. Second, we propose \textbf{AGKD}, an \textbf{A}symmetric \textbf{G}eometric \textbf{K}nowledge \textbf{D}istillation framework, as illustrated in Fig.~\ref{fig:motivation}(c). Built on a pretrained DINOv3 backbone, AGKD adopts multi-temporal learning during training and single-image retrieval at inference. It distills offline geometric correspondence knowledge for drone-to-satellite (D2S) ranking while leveraging complementary identity-based supervision for satellite-to-drone (S2D) retrieval, yielding discriminative descriptors robust to long-term appearance changes.

Our contributions are summarized as follows:
\begin{itemize}[leftmargin=*,itemsep=0em,topsep=0em,parsep=0em]
\item We introduce \textbf{LT-1652}, a long-term multi-temporal benchmark spanning 1995 to 2025, enabling evaluation under substantial temporal appearance drift.

\item We propose \textbf{AGKD}, an asymmetric geometric knowledge distillation framework that integrates geometry-guided ranking and identity-based supervision for robust cross-view retrieval.

\item AGKD achieves 93.38\% and 82.00\% Recall@1 in D2S and S2D retrieval, respectively, while maintaining efficient single-image inference.
\end{itemize}
\section{Related Work}
\label{sec:related_work}

\subsection{Drone-View Geo-Localization}
Drone-View geo-localization aims to retrieve geo-referenced satellite imagery corresponding to a given drone-view query. Since the introduction of University-1652~\cite{zheng2020university}, this task has been extensively studied as an image retrieval problem. Representative methods, such as LPN~\cite{wang2021each}, FSRA~\cite{dai2021transformer}, and Sample4Geo~\cite{deuser2023sample4geo}, enhance cross-view matching through regional feature modeling and discriminative representation learning. Recent studies further explore environmental robustness, prompt-based adaptation, and limited-supervision learning~\cite{wang2024multiple,wenweatherprompt,li2024learning,li2024unleashing,li2025unsupervised}. However, most existing methods focus on single-temporal settings, leaving long-term satellite appearance drift largely unexplored.

\subsection{Temporal Robustness in Geo-Localization}
Temporal robustness has received increasing attention in visual geo-localization. MTGL40-5~\cite{ma2023mtgl40} explores cross-time retrieval with multi-temporal satellite imagery, while IML-Net~\cite{yan2024iml} addresses cross-view localization under varying environmental conditions. Deuser et al.~\cite{deuser2025temporal} introduce CVTemporal to evaluate temporal shifts in ground-to-satellite localization, while Ye et al.~\cite{ye2025exploring} investigate low-altitude UAV localization using different reference maps, including historical satellite imagery. Despite these advances, decades-spanning multi-temporal benchmarks for D2S retrieval remain limited, and the potential of geometric correspondence knowledge for learning temporally robust retrieval representations remains underexplored.

\subsection{Temporal Modeling and Distillation}
Multi-temporal remote sensing leverages observations acquired at different times for change detection and temporal representation learning. Existing methods employ recurrent or Transformer-based architectures to capture temporal dependencies~\cite{chen2021remote,bandara2022transformer}. Recent approaches, such as Changen2~\cite{zheng2024changen2} and Change3D~\cite{zhu2025change3d}, further explore generative change modeling and video-based change representation learning. Unlike these methods, our focus is on learning discriminative cross-view representations under long-term temporal drift. Geometry-guided distillation has also been explored in cross-view localization, notably GeoDistill~\cite{tong2025geodistill}, which enhances local feature learning through teacher-student supervision. In contrast, AGKD distills offline geometric correspondence knowledge into asymmetric retrieval supervision, enabling robust global representations without inference-time geometric refinement.
\section{Benchmark and Evaluation}
\label{benchmark}

\subsection{LT-1652 Benchmark}
University-1652~\cite{zheng2020university} is a widely used benchmark for D2S geo-localization, providing only one satellite image per location. However, real-world satellite imagery can span decades, during which seasonal conditions, vegetation, imaging characteristics, and scene structures may change substantially. To capture such long-term appearance variations, we extend University-1652 into a multi-temporal benchmark, termed \textbf{LT-1652}.

\noindent\textbf{Image Collection and Annotation.}
We collect historical satellite imagery for locations in University-1652 using Google Earth historical imagery, covering the period from 1995 to 2025.
For each scene, the original satellite image is used as the reference observation, and historical images from different years are retrieved and manually verified. Within each scene, historical satellite observations are stored in chronological order, with numeric filenames indicating their relative acquisition order. 
To ensure spatial comparability across years, we adopt a fixed center alignment strategy and a unified cropping protocol, preserving the original split assignments for retained locations while expanding only the satellite observations.
We further remove duplicate scenes and images with severe misalignment, blur, low resolution, heavy occlusion, or unrecognizable content.
Because historical imagery availability and quality vary across locations, the number of usable satellite observations is non-uniform across scenes. We preserve this variability to reflect realistic historical imagery conditions.
After cleaning, the resulting benchmark contains 1,649 valid scene folders and 53,637 satellite images spanning 1995 to 2025, with 10 to 58 satellite observations per scene, as summarized in Tab.~\ref{tab:dataset_stats}.

\begin{figure}[t]
    \centering
    \includegraphics[width=\linewidth]{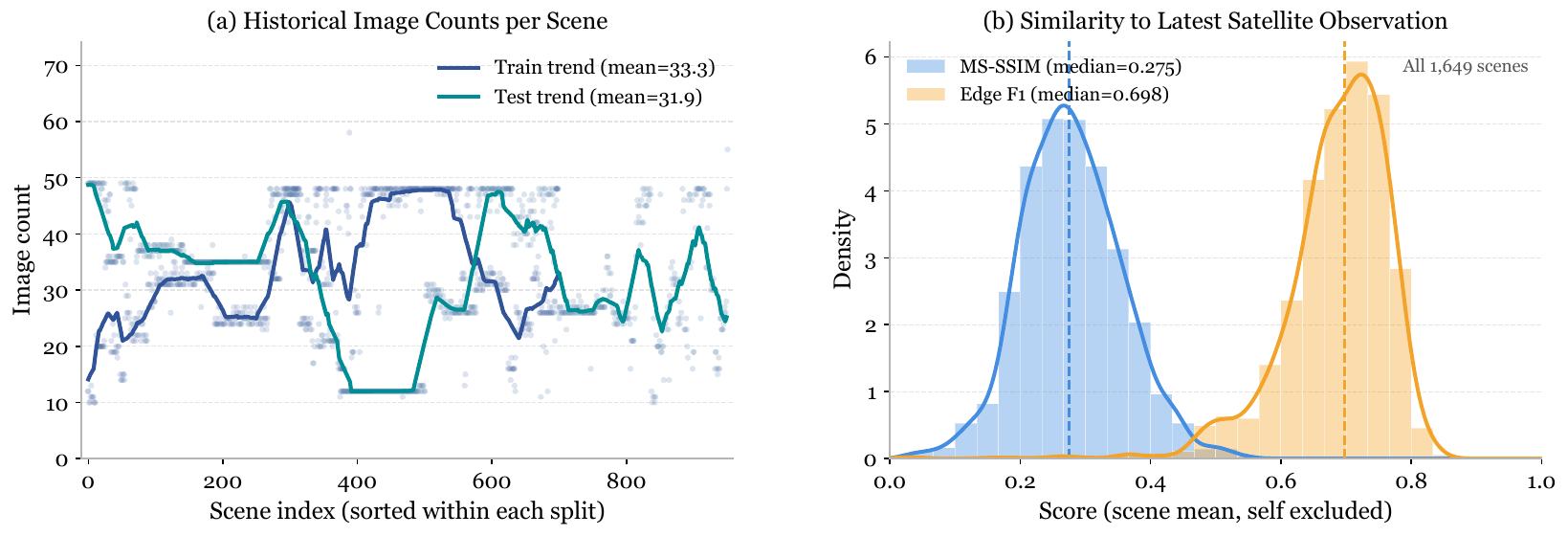}
    \setlength{\abovecaptionskip}{-5pt}
    \caption{Statistical analysis of LT-1652. (a) Historical satellite image counts per location
    in the training and test splits, highlighting non-uniform temporal coverage. (b) Distributions of scene-level mean MS-SSIM and edge F1-score relative to each location's latest historical satellite observation, computed over all 1,649 locations. Self-comparisons are excluded.}
    \label{fig:benchmark_analysis}
\end{figure}

\begin{figure}[t]
    \centering
    \includegraphics[width=\linewidth]{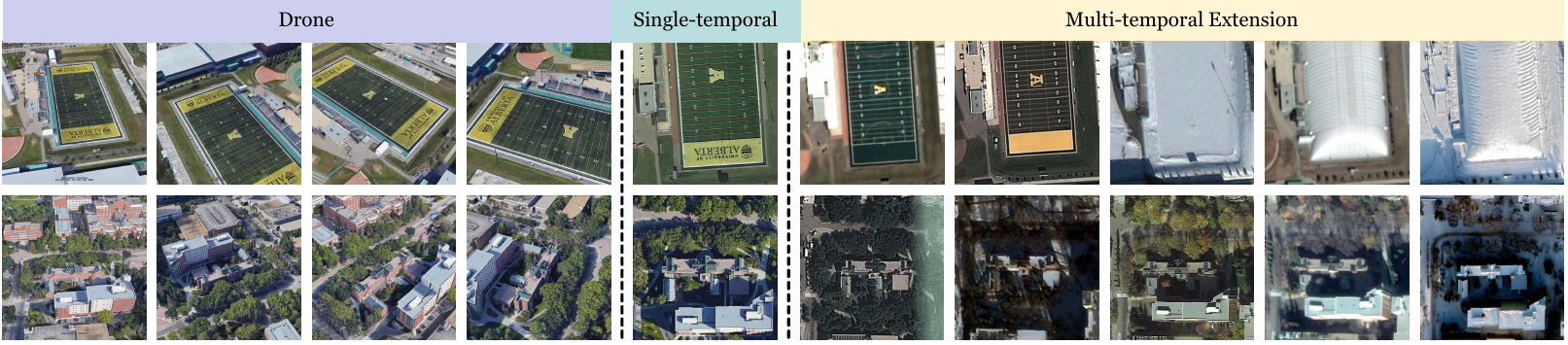}
    \setlength{\abovecaptionskip}{-5pt}
    \caption{Visual examples from University-1652 and LT-1652.}
    \label{fig:benchmark_overview}
\end{figure}

\noindent\textbf{Dataset Analysis.}
Fig.~\ref{fig:benchmark_overview} illustrates the visual differences between the original single-temporal University-1652 and the proposed multi-temporal benchmark LT-1652. Compared with the original setting, the drone side already contains substantial viewpoint variation, while the satellite side additionally introduces long-term appearance drift across historical observations.
We analyze the distribution of historical image counts and visual consistency across all 1,649 locations, as shown in Fig.~\ref{fig:benchmark_analysis}. The non-uniform observation counts reflect
historical imagery availability. For each location, we select its latest historical satellite observation as the reference and compare it with every earlier observation. We then average MS-SSIM~\cite{wang2003multiscale} and edge F1-score~\cite{martin2004learning} over the earlier observations to obtain one mean score per location, excluding self-comparisons.
Across all 1,649 scene-level means, the median MS-SSIM is 0.275 and the median edge F1-score is 0.698. Their distributions reveal variation in image-based appearance and edge consistency across historical observations of the same geographic locations. Additional details are provided in the supplementary material.

\begin{table}[t]
\centering
\small
\caption{Statistics of the original University-1652 and the proposed long-term multi-temporal benchmark LT-1652.}
\label{tab:dataset_stats}
\resizebox{\linewidth}{!}{
\begin{tabular}{llr}
\toprule
\textbf{Benchmark} & \textbf{Item} & \textbf{Value} \\
\midrule
\multirow{3}{*}{University-1652}
& Training images / classes           & 50,218 / 701 \\
& Query drone images / classes        & 37,855 / 701 \\
& Gallery satellite images / classes  & 951 / 951 \\
\midrule
\multirow{4}{*}{LT-1652}
& Number of scene folders             & 1,649 \\
& Number of satellite images          & 53,637 \\
& Temporal coverage (years)           & 1995--2025 \\
& Satellite observations per scene (range)        & 10--58 \\
\bottomrule
\end{tabular}
}
\end{table}

\subsection{Retrieval Protocol}
We extend the standard cross-view retrieval protocol~\cite{zheng2020university,zhu2023sues} to a multi-temporal, location-level setting, with 700 query locations and 950 gallery locations, including 250 distractors.
For D2S retrieval, drone images serve as queries against a multi-temporal satellite gallery, where all historical observations of the same location are treated as positives.
For S2D retrieval, each historical satellite observation serves as an independent query against a fixed drone gallery, with same-location drone images considered positives.
\begin{figure*}[t]
    \centering
    \includegraphics[width=\textwidth]{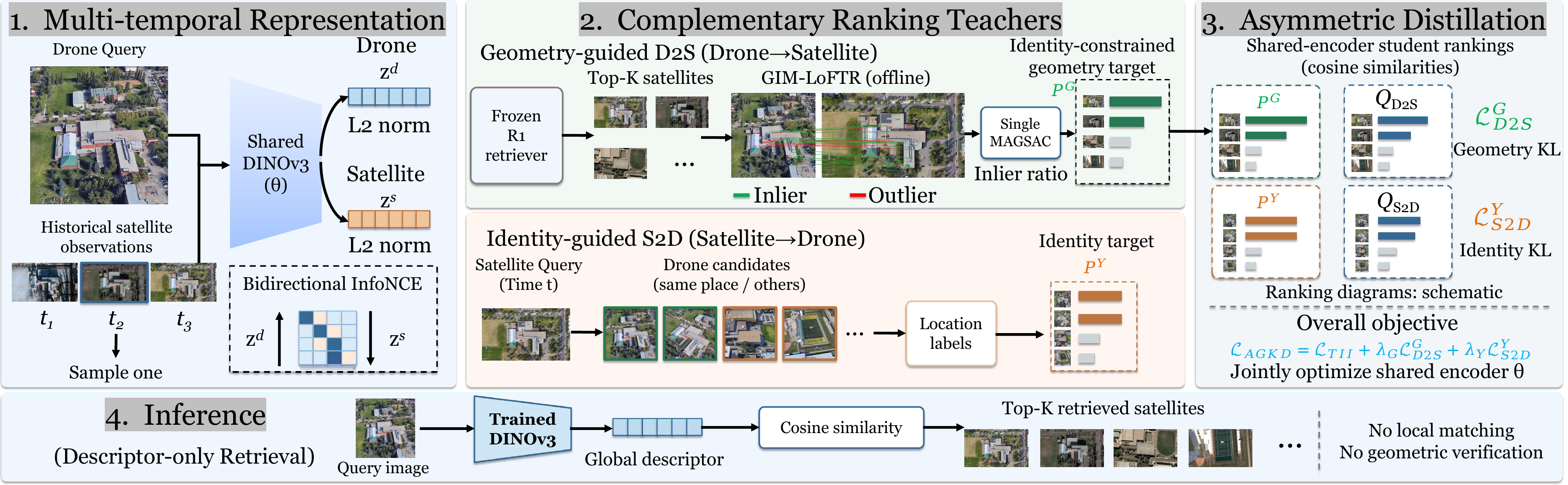}
    \setlength{\abovecaptionskip}{-5pt}
    \caption{
    Overview of the proposed AGKD framework.
    A shared DINOv3 encoder learns discriminative global descriptors through multi-temporal contrastive learning.
    During training, offline geometric correspondence evidence guides D2S ranking, while complementary identity-based supervision enhances S2D retrieval.
    The asymmetric knowledge distillation jointly optimizes a shared representation, enabling efficient single-image retrieval without inference-time geometric matching or refinement.
    }
    \label{fig:method}
\end{figure*}
We report Recall@1 and mean average precision (mAP) over full-gallery rankings, with AP computed as the mean precision at relevant ranks.
Since temporal expansion changes gallery composition in D2S and query composition in S2D, all methods are compared under the same protocol within each setting. 
In addition to the full multi-temporal retrieval protocol, we evaluate sensitivity to historical satellite observations using five normalized within-scene chronological positions, $r\in\{0,0.25,0.5,0.75,1\}$. At each position, the nearest-ranked observation is selected for each location, yielding a single-observation satellite gallery with a fixed size of 950 images. This protocol isolates the effect of selecting different historical satellite references without changing the query locations or gallery size. For S2D retrieval, satellite observations at the same relative chronological positions serve as queries against a fixed drone gallery. Since exact acquisition dates are unavailable, the positions do not represent measured temporal gaps. Further evaluation details are provided in the supplementary material.

\section{Methodology}
\label{sec:methods}

As illustrated in Fig.~\ref{fig:method}, AGKD learns robust global representations for long-term multi-temporal drone--satellite localization. It first establishes temporal identity invariance through multi-temporal contrastive learning. The adapted encoder is then used for offline candidate retrieval and geometric correspondence analysis. Finally, asymmetric distillation integrates geometry-guided D2S ranking with identity-based S2D supervision to refine the shared representation. At inference, both directions rely solely on global descriptor similarity.

\subsection{Temporal Identity Invariance}
\label{sec:agkd_temporal}

We study location-level drone--satellite retrieval with multiple historical satellite observations per location. Let $I_i^d$ denote a drone image with geographic identity $y_i$, and let $\mathcal{S}_{y_i}=\{I_{i,t}^{s}\}_{t\in\mathcal{T}_{y_i}}$ denote the corresponding satellite observations, indexed in chronological order. All observations in $\mathcal{S}_{y_i}$ share the same location identity despite changes in appearance and scene structure. Our goal is to learn global descriptors for bidirectional D2S and S2D retrieval across historical observations.

\noindent\textbf{Shared global representation.}
We use a shared DINOv3 backbone~\cite{simeoni2025dinov3} to extract an $\ell_2$-normalized descriptor $z_\theta(I)\in\mathbb{R}^{d}$ from drone and satellite images. Their cosine similarity is
\begin{equation}
    s_\theta(I,I')=z_\theta(I)^\top z_\theta(I').
    \label{eq:agkd_similarity}
\end{equation}
The shared encoder maps both views and all satellite observations into a common location-discriminative representation.

\noindent\textbf{Multi-temporal identity sampling.}
For each training batch, we sample $B$ distinct locations, with one drone image $I_i^d$ and one satellite observation $I_{i,t_i}^{s}$ per location. The satellite observation index $t_i$ varies across training iterations, exposing the model to different historical appearances of each geographic identity. Distinct locations serve as in-batch negatives. With the cross-view logit matrix $A_{ij}=s_\theta(I_i^d,I_{j,t_j}^{s})/\tau_c$, we minimize symmetric InfoNCE~\cite{oord2018representation}:
\begin{equation}
\begin{split}
    \mathcal{L}_{\mathrm{TII}}=-\frac{1}{2B}\sum_{i=1}^{B}\Bigg[
    &\log\frac{\exp(A_{ii})}{\sum_{j=1}^{B}\exp(A_{ij})}\\[-2pt]
    +\;&\log\frac{\exp(A_{ii})}{\sum_{j=1}^{B}\exp(A_{ji})}
    \Bigg].
\end{split}
\label{eq:agkd_tii}
\end{equation}
This training stage builds location identity representations across historical satellite appearances. We then freeze a copy of the adapted encoder for offline candidate retrieval and correspondence analysis, and initialize the distillation-stage student from the adapted weights.

\subsection{Geometric Evidence as a Ranking Teacher}
\label{sec:agkd_geometry}

\noindent\textbf{Offline correspondence evidence.}
For each training drone query $q$, the frozen encoder retrieves its top-$K$ satellite candidates $\mathcal{C}_{q}^{s}$, with $K=20$. Geographic identities partition the candidates into positives $\mathcal{P}_{q}=\{j\in\mathcal{C}_{q}^{s}:y_j=y_q\}$ and negatives $\mathcal{N}_{q}=\mathcal{C}_{q}^{s}\setminus\mathcal{P}_{q}$. Each query with $|\mathcal{P}_q|>0$ contributes to D2S ranking distillation; the contrastive objective is applied to all training batches. For each candidate $j$, GIM-LoFTR~\cite{shen2024gim} extracts tentative cross-view correspondences
\begin{equation}
    \mathcal{M}_{qj}=\{(p_{k}^{d},p_{k}^{s})\}_{k=1}^{n_{qj}}.
    \label{eq:agkd_matches}
\end{equation}
We estimate a homography with MAGSAC~\cite{barath2020magsac++}, obtaining inlier indicators $b_{qj,k}\in\{0,1\}$. Correspondence matching and homography estimation are performed offline using the frozen retrieval candidates.

\noindent\textbf{Geometric ranking score.}
We define a validity indicator $a_{qj}\in\{0,1\}$ based on correspondence support, inlier consistency, and homography quality. The validity-gated geometric score is
\begin{equation}
    g_{qj}=\begin{cases}
        \displaystyle\frac{\sum_{k=1}^{n_{qj}}b_{qj,k}}{\max(n_{qj},1)},
        & a_{qj}=1,\\[5pt]
        0, & a_{qj}=0.
    \end{cases}
    \label{eq:agkd_geo_score}
\end{equation}
The resulting score captures the strength of reliable local geometric agreement. Within the same geographic identity, it distinguishes satellite observations by their correspondence reliability and provides a preference signal for global descriptor learning.

\noindent\textbf{Identity-constrained teacher distribution.}
For a query with $|\mathcal{P}_q|>0$, we combine a uniform identity prior with geometry-based preferences over the positive candidates:
\begin{equation}
\begin{split}
    \rho_{qj}^{G}={}&\frac{1-\beta}{|\mathcal{P}_q|}
    +\beta\frac{\exp(g_{qj}/\tau_g)}
    {\sum_{k\in\mathcal{P}_q}\exp(g_{qk}/\tau_g)},
    \quad j\in\mathcal{P}_q,
\end{split}
\label{eq:agkd_positive_preference}
\end{equation}
where $\tau_g$ controls preference sharpness and $\beta\in[0,1)$ balances geometric preferences with uniform identity supervision. The preference is normalized over all same-location candidates, including those assigned a zero geometric score. The geometric preference modifies the identity-only target when multiple retrieved positives have unequal geometric scores; otherwise, it reduces to uniform identity supervision. Among 6,421 offline teacher queries, 6,026 (93.85\%) exhibit non-uniform geometric preferences, indicating broad coverage of geometry-guided supervision. Further details are provided in the supplementary material.

To preserve location-level relevance, positive candidates receive a total probability mass $\mu_q$, and negatives share the remaining mass uniformly. We set $\mu_q=\mu$ when $|\mathcal{N}_q|>0$, and $\mu_q=1$ otherwise. The D2S teacher target is
\begin{equation}
    P^{G}_{qj}=\begin{cases}
        \mu_q\rho_{qj}^{G}, & j\in\mathcal{P}_{q},\\[3pt]
        \displaystyle\frac{1-\mu_q}{|\mathcal{N}_{q}|},
        & j\in\mathcal{N}_{q},\ |\mathcal{N}_{q}|>0.
    \end{cases}
    \label{eq:agkd_teacher_geom}
\end{equation}
We use $\beta=0.5$, $\mu=0.95$, and $\tau_g=0.1$. Queries without positive retrieved candidates contribute to temporal identity learning, while D2S distillation is evaluated over the remaining queries. The candidate lists and geometric evidence are fixed offline, yielding stationary teacher targets throughout student optimization.

\subsection{Asymmetric Bidirectional Distillation}
\label{sec:agkd_distillation}

\noindent\textbf{Complementary directional supervision.}
The two retrieval directions receive complementary supervision in the same embedding space. D2S uses the geometry-informed target $P^{G}$ from Eq.~\eqref{eq:agkd_teacher_geom}. For S2D, a satellite query $u$ is paired with all available same-location drone candidates and 20 different-location negatives, forming $\mathcal{C}_{u}^{d}=\mathcal{P}_{u}\cup\mathcal{N}_{u}$. Its identity-based teacher distribution is
\begin{equation}
    P^{Y}_{uj}=\begin{cases}
        \mu/|\mathcal{P}_{u}|, & j\in\mathcal{P}_{u},\\
        (1-\mu)/|\mathcal{N}_{u}|, & j\in\mathcal{N}_{u}.
    \end{cases}
    \label{eq:agkd_teacher_label}
\end{equation}
Thus, D2S learns a reliability-weighted ordering of historical satellite positives, while S2D reinforces identity discrimination across drone candidates.

\noindent\textbf{Shared-student distillation.}
For direction $r\in\{D2S,S2D\}$ and its candidate set $\mathcal{C}_{q}^{r}$, the shared student produces
\begin{equation}
    Q_{\theta}^{r}(j\mid q)=
    \frac{\exp\big(s_\theta(q,j)/\tau_s\big)}
    {\sum_{k\in\mathcal{C}_{q}^{r}}\exp\big(s_\theta(q,k)/\tau_s\big)},
    \label{eq:agkd_student}
\end{equation}
with student ranking temperature $\tau_s=0.07$. Let $\mathcal{D}_{D2S}^{+}$ denote the distribution of D2S training queries containing at least one retrieved positive, and let $\mathcal{D}_{S2D}$ denote the S2D training-query distribution. The direction-specific objectives are
\begin{equation}
\begin{split}
    \mathcal{L}_{D2S}^{G}
    &=\mathbb{E}_{q\sim\mathcal{D}_{D2S}^{+}}\!\left[
        D_{\mathrm{KL}}\!\left(P_{q}^{G}\,\|\,Q_{\theta,q}^{D2S}\right)\right],\\
    \mathcal{L}_{S2D}^{Y}
    &=\mathbb{E}_{u\sim\mathcal{D}_{S2D}}\!\left[
        D_{\mathrm{KL}}\!\left(P_{u}^{Y}\,\|\,Q_{\theta,u}^{S2D}\right)\right].
\end{split}
\label{eq:agkd_kl}
\end{equation}
The complete training objective is
\begin{equation}
    \boxed{\mathcal{L}_{\mathrm{AGKD}}
    =\mathcal{L}_{\mathrm{TII}}
    +\lambda_G\mathcal{L}_{D2S}^{G}
    +\lambda_Y\mathcal{L}_{S2D}^{Y}.}
    \label{eq:agkd_total}
\end{equation}
We use $\lambda_G=0.2$ and $\lambda_Y=0.1$. Both directional objectives optimize the same encoder, integrating geometric preferences and identity-based ranking supervision into shared global descriptors.

\noindent\textbf{Descriptor-only inference.}
At inference, both D2S and S2D rely solely on precomputed descriptors and cosine similarity (Eq.~\eqref{eq:agkd_similarity}), eliminating local matching, geometric reranking, and temporal stacks.
\section{Experiments}
\label{sec:experiments}

\begin{figure*}[t]
    \centering
    \includegraphics[width=\textwidth]{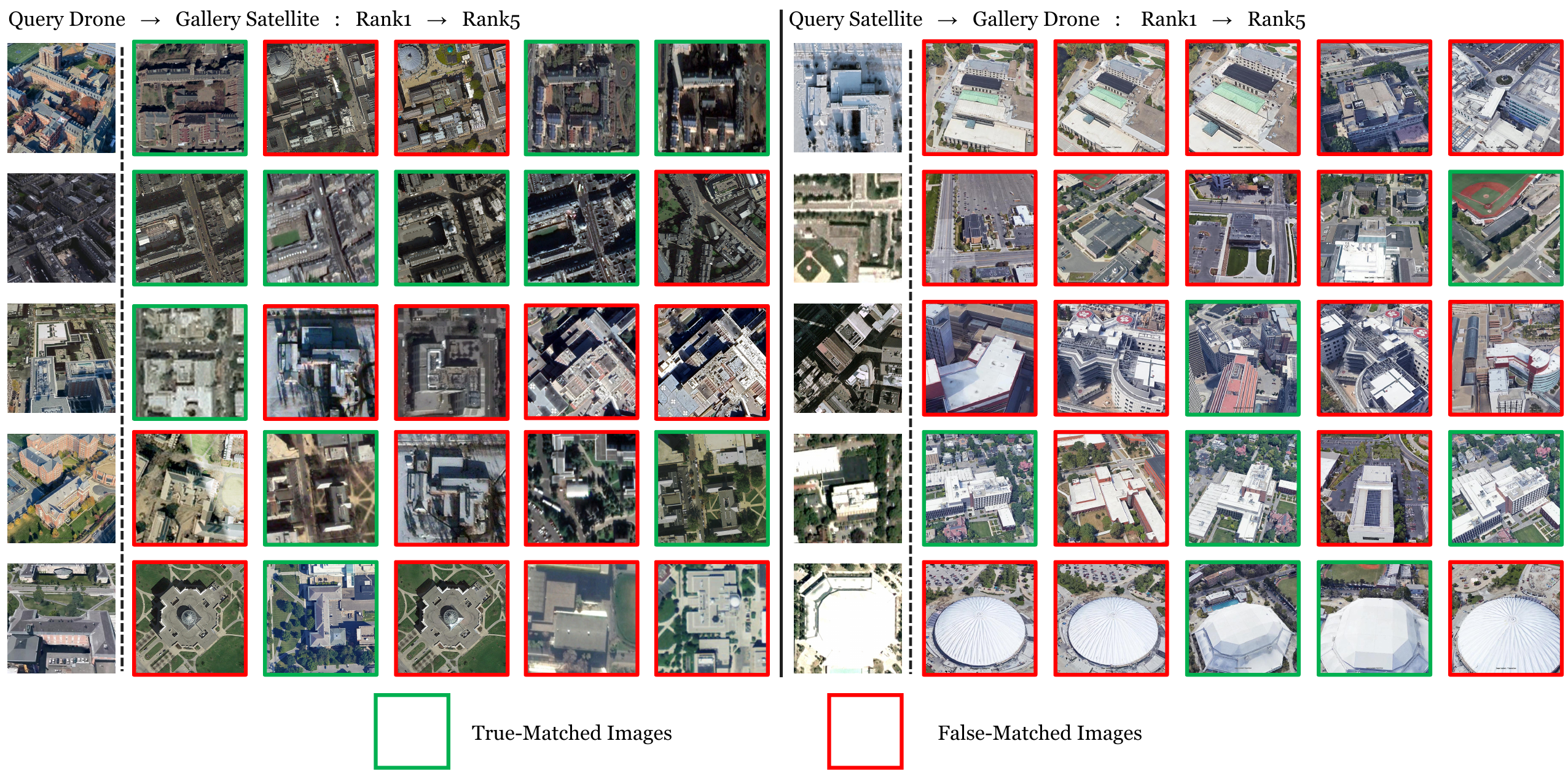}
    \caption{Qualitative retrieval results on LT-1652. The left and right panels show D2S and S2D retrieval, respectively. For each query, the top five retrieved candidates are displayed in descending order of similarity. Green and red boxes indicate correct and incorrect matches, respectively.}
    \label{fig:qualitative_results}
\end{figure*}

\subsection{Experimental Setup}
\label{sec:exp_setup}

\noindent\textbf{Benchmarks and Metrics.}
We evaluate AGKD on LT-1652 using full-gallery, location-level retrieval in both D2S and S2D directions. D2S comprises 37,801 drone queries and 30,329 satellite gallery images, while S2D comprises 22,045 satellite queries and 51,301 drone gallery images. The test set includes 700 query locations and 950 satellite-gallery locations, of which 250 are distractors. All gallery images sharing the query location are considered relevant, regardless of acquisition time. We report Recall@1 (R@1) and mean average precision (mAP), both in percent, with additional ranked-list statistics provided in the supplementary material. We further evaluate single-temporal  retrieval and cross-dataset transfer on SUES200~\cite{zhu2023sues}, DenseUAV~\cite{dai2023vision}, and IRVL-328~\cite{liu2025object}. For fair comparisons, both settings share the same cleaned location split, differing only in the number of satellite observations per location.

\noindent\textbf{Training and Inference.}
We adopt a shared DINOv3 ViT-B/16 encoder~\cite{simeoni2025dinov3} with $384\!\times\!384$ input resolution. Training comprises two ten-epoch stages over 699 locations. The first stage performs multi-temporal identity adaptation (R1) with 32 locations per batch and 220 optimizer updates. The second stage performs continued training or ranking distillation with four locations per batch and 1,750 updates. Each training pair contains one drone image and one satellite observation, with historical observations sampled across iterations. All multi-temporal variants share the same R1 initialization, sampling plan, and training budget, while the single-temporal  control uses a fixed satellite observation per location under the same split and budget. Geometric supervision is constructed offline using GIM-LoFTR~\cite{shen2024gim} and MAGSAC~\cite{barath2020magsac++}. At inference, retrieval relies solely on cosine similarity between query and cached gallery descriptors. All experiments use seed 42, with confidence intervals estimated from 2,000 paired location-level bootstrap resamples.

\subsection{In-Domain Retrieval}
\label{sec:in_domain}

\begin{table}[t]
\centering
\footnotesize
\setlength{\tabcolsep}{1.5pt}
\renewcommand{\arraystretch}{1.03}
\caption{In-domain results on the cleaned University-1652~\cite{zheng2020university} split under single-temporal (ST) retrieval and the proposed multi-temporal (MT) LT-1652 benchmark. ST results are shown in gray and MT results in black. \textbf{Bold} and \underline{underlined} denote the best and second-best MT results, respectively.
}
\label{tab:main_results}
\resizebox{\linewidth}{!}{%
\begin{tabular}{lcccccccc}
\toprule
\multirow{3}{*}{\textbf{Method}}
& \multicolumn{4}{c}{\textit{Drone\,$\to$\,Satellite (D2S)}}
& \multicolumn{4}{c}{\textit{Satellite\,$\to$\,Drone (S2D)}} \\
\cmidrule(lr){2-5}\cmidrule(lr){6-9}
& \multicolumn{2}{c}{{\tt\scriptsize Recall@1}}
& \multicolumn{2}{c}{{\tt\scriptsize mAP}}
& \multicolumn{2}{c}{{\tt\scriptsize Recall@1}}
& \multicolumn{2}{c}{{\tt\scriptsize mAP}} \\
\cmidrule(lr){2-3}\cmidrule(lr){4-5}
\cmidrule(lr){6-7}\cmidrule(lr){8-9}
& {\tt\scriptsize\textcolor{gray}{ST}} & {\tt\scriptsize MT}
& {\tt\scriptsize\textcolor{gray}{ST}} & {\tt\scriptsize MT}
& {\tt\scriptsize\textcolor{gray}{ST}} & {\tt\scriptsize MT}
& {\tt\scriptsize\textcolor{gray}{ST}} & {\tt\scriptsize MT} \\
\midrule
Triplet\_Loss~\cite{zheng2020university}
  & \textcolor{gray}{55.18} & 48.01
  & \textcolor{gray}{59.97} & 40.36
  & \textcolor{gray}{63.62} & 61.58
  & \textcolor{gray}{53.85} & 39.77 \\
FSRA~\cite{dai2021transformer}
  & \textcolor{gray}{82.25} & 47.98
  & \textcolor{gray}{84.82} & 24.11
  & \textcolor{gray}{87.87} & 40.60
  & \textcolor{gray}{81.53} & 24.26 \\
RK-Net~\cite{lin2022}
  & \textcolor{gray}{66.13} & 62.95
  & \textcolor{gray}{70.23} & 39.91
  & \textcolor{gray}{80.17} & 61.22
  & \textcolor{gray}{65.76} & 39.83 \\
Sample4Geo~\cite{deuser2023sample4geo}
  & \textcolor{gray}{92.65} & 83.53
  & \textcolor{gray}{93.81} & 48.70
  & \textcolor{gray}{95.14} & 73.94
  & \textcolor{gray}{91.39} & \underline{64.34} \\
SafeNet~\cite{2025A}
  & \textcolor{gray}{86.98} & 82.19
  & \textcolor{gray}{88.85} & 54.77
  & \textcolor{gray}{91.22} & 71.19
  & \textcolor{gray}{86.06} & 54.47 \\
MCCG~\cite{Shen2024MCCG}
  & \textcolor{gray}{89.64} & 67.66
  & \textcolor{gray}{91.32} & 40.87
  & \textcolor{gray}{94.30} & 57.02
  & \textcolor{gray}{89.39} & 39.46 \\
MFRGN~\cite{2024MFRGN}
  & \textcolor{gray}{94.33} & 67.27
  & \textcolor{gray}{95.24} & 56.09
  & \textcolor{gray}{96.15} & 72.65
  & \textcolor{gray}{93.94} & 63.34 \\
WeatherPrompt~\cite{wenweatherprompt}
  & \textcolor{gray}{82.78} & \underline{86.19}
  & \textcolor{gray}{85.18} & \underline{61.61}
  & \textcolor{gray}{89.16} & \underline{74.18}
  & \textcolor{gray}{81.80} & 59.49 \\
\midrule
\textbf{AGKD (Ours)}
  & \textcolor{gray}{87.75} & \textbf{93.38}
  & \textcolor{gray}{91.82} & \textbf{72.34}
  & \textcolor{gray}{95.44} & \textbf{82.00}
  & \textcolor{gray}{86.35} & \textbf{72.59} \\
\bottomrule
\end{tabular}%
}
\end{table}

\begin{table*}[t]
\centering
\small
\setlength{\tabcolsep}{3.2pt}
\renewcommand{\arraystretch}{1.1}
\caption{Cross-domain generalization on SUES200~\cite{zhu2023sues}, DenseUAV~\cite{dai2023vision}, and IRVL-328~\cite{liu2025object}. 
Gray and black denote models trained on the cleaned single-temporal University-1652 (ST) and multi-temporal LT-1652 (MT) settings, respectively. 
\textbf{Bold} marks the highest MT score in each metric column. 
\textcolor{green!55!black}{Avg.\,$\Delta$} denotes the average MT improvement over ST.}
\label{tab:cross_domain_full}
\resizebox{\textwidth}{!}{%
\begin{tabular}{l l  cc cc  cc cc  cc cc  cc cc  cc  cc cc  c}
\toprule
\multirow{3}{*}{\textbf{Method}} &
\multirow{3}{*}{\textbf{Train}} &
\multicolumn{4}{c}{\textit{SUES200 (150m)}} &
\multicolumn{4}{c}{\textit{SUES200 (200m)}} &
\multicolumn{4}{c}{\textit{SUES200 (250m)}} &
\multicolumn{4}{c}{\textit{SUES200 (300m)}} &
\multicolumn{2}{c}{\textit{DenseUAV}} &
\multicolumn{4}{c}{\textit{IRVL-328}} & \\
\cmidrule(lr){3-6}\cmidrule(lr){7-10}\cmidrule(lr){11-14}\cmidrule(lr){15-18}
\cmidrule(lr){19-20}\cmidrule(lr){21-24}
& &
\multicolumn{2}{c}{\textit{D2S}} & \multicolumn{2}{c}{\textit{S2D}} &
\multicolumn{2}{c}{\textit{D2S}} & \multicolumn{2}{c}{\textit{S2D}} &
\multicolumn{2}{c}{\textit{D2S}} & \multicolumn{2}{c}{\textit{S2D}} &
\multicolumn{2}{c}{\textit{D2S}} & \multicolumn{2}{c}{\textit{S2D}} &
\multicolumn{2}{c}{\textit{D2S}} &
\multicolumn{2}{c}{\textit{D2S}} & \multicolumn{2}{c}{\textit{S2D}} & \\
\cmidrule(lr){3-4}\cmidrule(lr){5-6}\cmidrule(lr){7-8}\cmidrule(lr){9-10}
\cmidrule(lr){11-12}\cmidrule(lr){13-14}\cmidrule(lr){15-16}\cmidrule(lr){17-18}
\cmidrule(lr){19-20}\cmidrule(lr){21-22}\cmidrule(lr){23-24}
& & {\tt\small R@1} & {\tt\small mAP} & {\tt\small R@1} & {\tt\small mAP}
  & {\tt\small R@1} & {\tt\small mAP} & {\tt\small R@1} & {\tt\small mAP}
  & {\tt\small R@1} & {\tt\small mAP} & {\tt\small R@1} & {\tt\small mAP}
  & {\tt\small R@1} & {\tt\small mAP} & {\tt\small R@1} & {\tt\small mAP}
  & {\tt\small R@1} & {\tt\small mAP}
  & {\tt\small R@1} & {\tt\small mAP} & {\tt\small R@1} & {\tt\small mAP}
  & \textit{Avg.\,$\Delta$} \\
\midrule

\multirow{2}{*}{Triplet\_Loss~\cite{zheng2020university}}
& \textcolor{gray}{ST}
  & \textcolor{gray}{30.35} & \textcolor{gray}{37.03} & \textcolor{gray}{25.32} & \textcolor{gray}{21.37}
  & \textcolor{gray}{37.92} & \textcolor{gray}{44.21} & \textcolor{gray}{39.24} & \textcolor{gray}{29.28}
  & \textcolor{gray}{40.56} & \textcolor{gray}{47.19} & \textcolor{gray}{44.30} & \textcolor{gray}{36.11}
  & \textcolor{gray}{43.04} & \textcolor{gray}{50.00} & \textcolor{gray}{55.70} & \textcolor{gray}{43.71}
  & \textcolor{gray}{2.32}  & \textcolor{gray}{2.01}
  & \textcolor{gray}{6.42}  & \textcolor{gray}{10.01} & \textcolor{gray}{12.50} & \textcolor{gray}{7.23}
  & \textcolor{gray}{---} \\
& MT
  & 65.04 & 69.69 & 63.29 & 55.74 & 78.13 & 81.55 & 83.54 & 73.80
  & 86.10 & 88.34 & 88.61 & 83.51 & 90.71 & 92.14 & 89.87 & 87.65
  & 23.85 & 14.16 & 16.97 & 23.19 & 33.59 & 12.55
  & \textcolor{green!55!black}{\small$+$33.5} \\
\addlinespace[3pt]

\multirow{2}{*}{FSRA~\cite{dai2021transformer}}
& \textcolor{gray}{ST}
  & \textcolor{gray}{46.66} & \textcolor{gray}{53.70} & \textcolor{gray}{45.57} & \textcolor{gray}{37.60}
  & \textcolor{gray}{58.63} & \textcolor{gray}{64.77} & \textcolor{gray}{58.23} & \textcolor{gray}{51.77}
  & \textcolor{gray}{66.81} & \textcolor{gray}{72.26} & \textcolor{gray}{69.62} & \textcolor{gray}{62.18}
  & \textcolor{gray}{73.34} & \textcolor{gray}{77.66} & \textcolor{gray}{78.48} & \textcolor{gray}{68.79}
  & \textcolor{gray}{12.18} & \textcolor{gray}{6.94}
  & \textcolor{gray}{12.14} & \textcolor{gray}{17.54} & \textcolor{gray}{17.19} & \textcolor{gray}{10.54}
  & \textcolor{gray}{---} \\
& MT
  & 56.41 & 62.61 & 72.15 & 54.38 & 71.01 & 75.46 & 82.28 & 69.25
  & 78.94 & 82.33 & 88.61 & 77.02 & 84.68 & 87.17 & 93.67 & 82.44
  & 19.18 & 11.69 & 12.68 & 18.49 & 27.34 & 11.22
  & \textcolor{green!55!black}{\small$+$11.7} \\
\addlinespace[3pt]

\multirow{2}{*}{RK-Net~\cite{lin2022}}
& \textcolor{gray}{ST}
  & \textcolor{gray}{27.37} & \textcolor{gray}{33.54} & \textcolor{gray}{20.25} & \textcolor{gray}{18.68}
  & \textcolor{gray}{32.91} & \textcolor{gray}{39.02} & \textcolor{gray}{29.11} & \textcolor{gray}{25.98}
  & \textcolor{gray}{34.96} & \textcolor{gray}{41.26} & \textcolor{gray}{32.91} & \textcolor{gray}{29.56}
  & \textcolor{gray}{36.23} & \textcolor{gray}{42.66} & \textcolor{gray}{37.97} & \textcolor{gray}{35.05}
  & \textcolor{gray}{2.79}  & \textcolor{gray}{2.14}
  & \textcolor{gray}{5.43}  & \textcolor{gray}{8.95}  & \textcolor{gray}{13.28} & \textcolor{gray}{7.47}
  & \textcolor{gray}{---} \\
& MT
  & 64.91 & 69.99 & 79.75 & 60.93 & 80.71 & 83.78 & 88.61 & 77.71
  & 86.51 & 88.55 & 91.14 & 84.46 & 89.72 & 91.57 & 92.41 & 87.64
  & 25.35 & 15.42 & 16.41 & 21.56 & 30.47 & 14.18
  & \textcolor{green!55!black}{\small$+$40.2} \\
\addlinespace[3pt]
\multirow{2}{*}{Sample4Geo~\cite{deuser2023sample4geo}}
& \textcolor{gray}{ST}
  & \textcolor{gray}{83.84} & \textcolor{gray}{86.70} & \textcolor{gray}{93.67} & \textcolor{gray}{85.71}
  & \textcolor{gray}{89.64} & \textcolor{gray}{91.59} & \textcolor{gray}{94.93} & \textcolor{gray}{92.18}
  & \textcolor{gray}{92.63} & \textcolor{gray}{94.12} & \textcolor{gray}{97.46} & \textcolor{gray}{94.50}
  & \textcolor{gray}{95.16} & \textcolor{gray}{96.24} & \textcolor{gray}{97.46} & \textcolor{gray}{94.88}
  & \textcolor{gray}{31.83} & \textcolor{gray}{23.37}
  & \textcolor{gray}{26.97} & \textcolor{gray}{35.21} & \textcolor{gray}{38.28} & \textcolor{gray}{27.68}
  & \textcolor{gray}{---} \\
& MT
  & \textbf{88.88} & 90.95 & 94.93 & 88.61
  & \textbf{94.35} & \textbf{95.41} & 97.46 & 94.12
  & 95.62 & 96.48 & 98.73 & 95.71
  & 97.77 & 98.20 & 98.73 & 96.48
  & 33.63 & 24.02 & 28.39 & 36.01 & 64.84 & 28.95
  & \textcolor{green!55!black}{\small$+$3.4} \\
\addlinespace[3pt]

\multirow{2}{*}{SafeNet~\cite{2025A}}
& \textcolor{gray}{ST}
  & \textcolor{gray}{61.80} & \textcolor{gray}{66.99} & \textcolor{gray}{74.68} & \textcolor{gray}{56.96}
  & \textcolor{gray}{72.46} & \textcolor{gray}{76.47} & \textcolor{gray}{84.81} & \textcolor{gray}{67.45}
  & \textcolor{gray}{80.23} & \textcolor{gray}{83.11} & \textcolor{gray}{83.54} & \textcolor{gray}{74.21}
  & \textcolor{gray}{82.48} & \textcolor{gray}{85.12} & \textcolor{gray}{89.87} & \textcolor{gray}{78.85}
  & \textcolor{gray}{29.47} & \textcolor{gray}{18.02}
  & \textcolor{gray}{24.06} & \textcolor{gray}{29.50} & \textcolor{gray}{35.16} & \textcolor{gray}{22.24}
  & \textcolor{gray}{---} \\
& MT
  & 80.56 & 83.51 & 91.14 & 77.22 & 88.58 & 90.42 & 93.67 & 86.48
  & 92.15 & 93.40 & 97.47 & 91.65 & 94.43 & 95.32 & 98.73 & 93.70
  & 49.89 & 34.35 & 33.41 & 39.66 & 46.88 & 29.17
  & \textcolor{green!55!black}{\small$+$13.8} \\
\addlinespace[3pt]

\multirow{2}{*}{MCCG~\cite{Shen2024MCCG}}
& \textcolor{gray}{ST}
  & \textcolor{gray}{73.92} & \textcolor{gray}{78.08} & \textcolor{gray}{84.81} & \textcolor{gray}{68.67}
  & \textcolor{gray}{84.66} & \textcolor{gray}{87.31} & \textcolor{gray}{91.14} & \textcolor{gray}{81.64}
  & \textcolor{gray}{89.44} & \textcolor{gray}{91.35} & \textcolor{gray}{93.67} & \textcolor{gray}{89.25}
  & \textcolor{gray}{91.90} & \textcolor{gray}{93.54} & \textcolor{gray}{96.20} & \textcolor{gray}{92.26}
  & \textcolor{gray}{24.71} & \textcolor{gray}{17.82}
  & \textcolor{gray}{21.66} & \textcolor{gray}{28.20} & \textcolor{gray}{34.38} & \textcolor{gray}{20.29}
  & \textcolor{gray}{---} \\
& MT
  & 79.06 & 82.59 & 93.67 & 79.78 & 90.03 & 91.85 & 96.20 & 89.99
  & 94.05 & 95.32 & \textbf{100.00} & 95.32
  & 96.71 & 97.48 & \textbf{100.00} & \textbf{97.58}
  & 45.65 & 32.34 & 36.38 & 43.12 & 44.53 & 27.80
  & \textcolor{green!55!black}{\small$+$7.9} \\
\addlinespace[3pt]
\multirow{2}{*}{MFRGN~\cite{2024MFRGN}}
& \textcolor{gray}{ST}
  & \textcolor{gray}{79.16} & \textcolor{gray}{82.92} & \textcolor{gray}{83.54} & \textcolor{gray}{72.65}
  & \textcolor{gray}{91.56} & \textcolor{gray}{93.16} & \textcolor{gray}{92.40} & \textcolor{gray}{85.20}
  & \textcolor{gray}{96.10} & \textcolor{gray}{96.85} & \textcolor{gray}{97.46} & \textcolor{gray}{89.93}
  & \textcolor{gray}{97.79} & \textcolor{gray}{98.20} & \textcolor{gray}{97.46} & \textcolor{gray}{92.33}
  & \textcolor{gray}{49.63} & \textcolor{gray}{35.78}
  & \textcolor{gray}{36.43} & \textcolor{gray}{44.19} & \textcolor{gray}{44.53} & \textcolor{gray}{23.37}
  & \textcolor{gray}{---} \\
& MT
  & 81.24 & 84.60 & 93.67 & 85.52 & 92.88 & 94.82 & \textbf{98.73} & 91.23
  & \textbf{96.76} & \textbf{97.24} & 98.73 & 94.12
  & \textbf{98.62} & \textbf{99.13} & 98.46 & 95.13
  & \textbf{56.41} & \textbf{42.59}
  & \textbf{45.69} & \textbf{51.98} & \textbf{77.34} & \textbf{44.36}
  & \textcolor{green!55!black}{\small$+$6.3} \\
\addlinespace[3pt]

\multirow{2}{*}{WeatherPrompt~\cite{wenweatherprompt}}
& \textcolor{gray}{ST}
  & \textcolor{gray}{62.00} & \textcolor{gray}{66.52} & \textcolor{gray}{73.42} & \textcolor{gray}{59.88}
  & \textcolor{gray}{72.20} & \textcolor{gray}{75.75} & \textcolor{gray}{82.28} & \textcolor{gray}{70.87}
  & \textcolor{gray}{77.29} & \textcolor{gray}{80.54} & \textcolor{gray}{91.14} & \textcolor{gray}{77.98}
  & \textcolor{gray}{80.63} & \textcolor{gray}{83.52} & \textcolor{gray}{88.61} & \textcolor{gray}{82.04}
  & \textcolor{gray}{11.37} & \textcolor{gray}{8.57}
  & \textcolor{gray}{15.40} & \textcolor{gray}{20.94} & \textcolor{gray}{24.22} & \textcolor{gray}{18.42}
  & \textcolor{gray}{---} \\
& MT
  & 75.19 & 78.97 & 81.01 & 68.83 & 81.11 & 84.16 & 83.54 & 77.73
  & 86.99 & 89.32 & 91.14 & 83.29 & 89.90 & 91.90 & 92.41 & 86.67
  & 25.61 & 17.57 & 23.84 & 30.11 & 34.38 & 21.55
  & \textcolor{green!55!black}{\small$+$7.8} \\
\midrule
\multirow{2}{*}{AGKD base (R2)}
& \textcolor{gray}{ST}
  & \textcolor{gray}{81.08} & \textcolor{gray}{87.93} & \textcolor{gray}{85.00} & \textcolor{gray}{77.72} & \textcolor{gray}{87.95} & \textcolor{gray}{92.41} & \textcolor{gray}{88.75} & \textcolor{gray}{86.74}
  & \textcolor{gray}{91.28} & \textcolor{gray}{94.31} & \textcolor{gray}{91.25} & \textcolor{gray}{90.69} & \textcolor{gray}{92.18} & \textcolor{gray}{94.86} & \textcolor{gray}{93.75} & \textcolor{gray}{93.08}
  & \textcolor{gray}{21.02} & \textcolor{gray}{17.62} & \textcolor{gray}{21.18} & \textcolor{gray}{34.01} & \textcolor{gray}{35.16} & \textcolor{gray}{14.71} & \textcolor{gray}{---} \\
& MT
  & 86.90 & 91.76 & \textbf{95.00} & 91.08 & 90.10 & 94.05 & 96.25 & 94.33
  & 93.53 & 96.36 & 97.50 & 95.79 & 94.83 & 97.04 & 97.50 & 96.37
  & 29.26 & 25.76 & 27.41 & 41.23 & 63.28 & 22.46 & \textcolor{green!55!black}{\small$+$6.60} \\
\addlinespace[3pt]
\multirow{2}{*}{\textbf{AGKD (Ours)}}
& \textcolor{gray}{ST}
  & \textcolor{gray}{83.58} & \textcolor{gray}{89.55} & \textcolor{gray}{91.25} & \textcolor{gray}{81.94} & \textcolor{gray}{89.93} & \textcolor{gray}{93.66} & \textcolor{gray}{93.75} & \textcolor{gray}{89.48}
  & \textcolor{gray}{93.03} & \textcolor{gray}{95.45} & \textcolor{gray}{92.50} & \textcolor{gray}{92.67} & \textcolor{gray}{93.73} & \textcolor{gray}{96.01} & \textcolor{gray}{95.00} & \textcolor{gray}{93.94}
  & \textcolor{gray}{20.29} & \textcolor{gray}{17.42} & \textcolor{gray}{21.85} & \textcolor{gray}{35.35} & \textcolor{gray}{42.19} & \textcolor{gray}{14.23} & \textcolor{gray}{---} \\
& \textbf{MT}
  & 88.73 & \textbf{93.01} & \textbf{95.00} & \textbf{92.27} & 91.75 & 95.03 & 97.50 & \textbf{95.30}
  & 95.13 & 97.19 & 97.50 & \textbf{96.65} & 96.30 & 97.85 & 97.50 & 97.05
  & 30.97 & 27.03 & 27.81 & 41.33 & 63.28 & 21.84 & \textcolor{green!55!black}{\small$+$5.42} \\
\bottomrule
\end{tabular}%
}
\end{table*}

\noindent\textbf{Quantitative comparison.}
Tab.~\ref{tab:main_results} compares representative cross-view retrieval methods under the
single-temporal and multi-temporal training and evaluation settings. The MT benchmark introduces substantial temporal appearance variation and a larger satellite observation set, resulting in different retrieval conditions from the original ST benchmark. Under the same MT evaluation protocol, AGKD achieves the best performance across all four metrics, obtaining 93.38\% / 72.34\% Recall@1 / mAP for D2S and 82.00\% / 72.59\% for S2D. These results surpass the strongest competing methods by 7.19 / 10.73 and 7.82 / 8.25 percentage points, respectively. AGKD also maintains competitive performance under the ST setting. These results demonstrate the effectiveness of AGKD for multi-temporal cross-view retrieval.

\noindent\textbf{Qualitative Results.}
Fig.~\ref{fig:qualitative_results} shows representative retrieval examples for both D2S and S2D. The proposed method frequently retrieves correct candidates within top ranks despite large viewpoint gaps and temporal drift, particularly when scenes contain distinctive geometric structures. Failure cases typically occur when the target scene undergoes substantial structural change or when multiple locations share highly similar spatial layouts.
\begin{figure}[t]
    \centering
    \includegraphics[width=\linewidth]{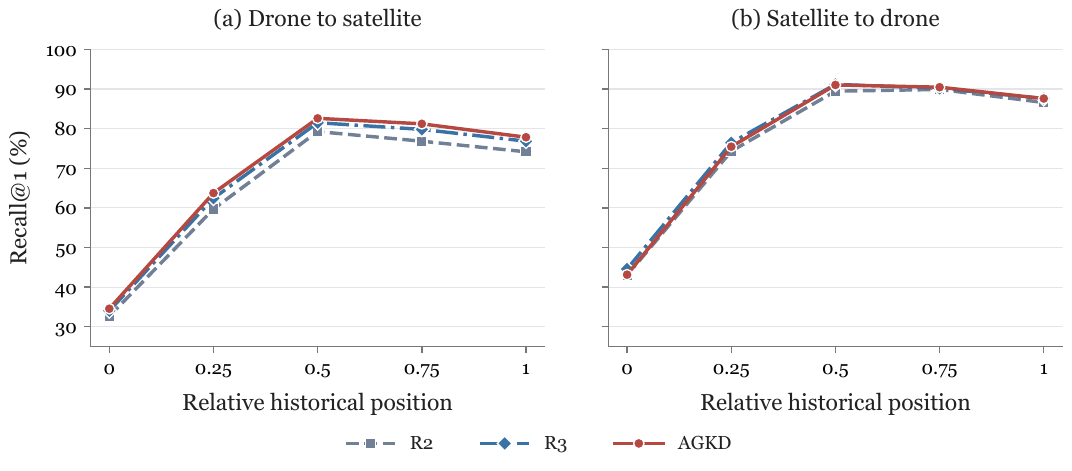}
    \caption{Retrieval Recall@1 across five relative chronological positions, from the earliest to the latest satellite observation within each scene.}
    \label{fig:temporal_rank}
\end{figure}

\noindent\textbf{Chronological Reference Evaluation.}
Fig.~\ref{fig:temporal_rank} examines retrieval performance across five relative chronological positions using fixed-size single-observation satellite galleries. AGKD consistently outperforms R2 and R3 in D2S retrieval across all positions while maintaining competitive S2D performance. These results demonstrate the effectiveness of geometry-guided learning across different historical reference selections. The positions represent relative chronological order rather than absolute temporal intervals. Detailed comparisons are provided in the supplementary material.

\subsection{Cross-Domain Generalization}
\label{sec:cross_domain}

\noindent\textbf{Transfer results.}
To evaluate whether multi-temporal supervision improves cross-domain generalization, we train our models under either the single-temporal or multi-temporal setting using the same retained training locations, and evaluate them on SUES200~\cite{zhu2023sues}, DenseUAV~\cite{dai2023vision}, and IRVL-328~\cite{liu2025object}. For fairness, one duplicated location in SUES200 (scenes \#0058 and \#0071) is removed. All evaluations follow identical target-domain protocols without target-domain fine-tuning.
Tab.~\ref{tab:cross_domain_full} demonstrates the effectiveness of multi-temporal training for cross-domain transfer. Compared with its single-temporal counterpart, AGKD improves all 22 reported metrics, achieving an average gain of $\Delta=5.42$ percentage points. Notably, D2S Recall@1 on DenseUAV increases from 20.29\% to 30.97\%, while S2D Recall@1 on IRVL-328 improves from 42.19\% to 63.28\%. The InfoNCE baseline also benefits substantially from multi-temporal training, with an average improvement of 6.60 points, indicating that the gains are not restricted to our distillation framework.
Compared with the MT-trained InfoNCE baseline, AGKD improves 17 of the 22 cross-domain metrics, matches four, and slightly underperforms on IRVL-328 S2D mAP. These results demonstrate the generalization benefits of complementary ranking supervision while highlighting the importance of multi-temporal representation learning. 

To further evaluate the generalization capability of our model, following~\cite{wenweatherprompt}, we assess cross-weather robustness to examine how multi-temporal representations generalize under diverse weather conditions, with detailed results provided in the supplementary material.

\subsection{Ablation Study}
\label{sec:ablation}

\begin{table}[t]
\centering
\footnotesize
\setlength{\tabcolsep}{2.7pt}
\renewcommand{\arraystretch}{1.06}
\caption{Training-regime and supervision ablations on the identical MT LT-1652 test gallery (\%). ST/MT refer to \emph{training data}. All MT second-stage variants share the same R1 initialization and training budget. Geo-Q includes additional geometric-quality cues.}
\label{tab:ablation}
\resizebox{\columnwidth}{!}{%
\begin{tabular}{llccccc}
\toprule
& & & \multicolumn{2}{c}{D2S} & \multicolumn{2}{c}{S2D} \\
\cmidrule(lr){4-5}\cmidrule(lr){6-7}
ID & Supervision & Train & R@1 & mAP & R@1 & mAP \\
\midrule
R2 & InfoNCE & ST & 81.39 & 43.59 & 59.04 & 44.40 \\
AGKD & Geo + S2D label & ST & 87.58 & 48.66 & 61.35 & 48.70 \\
\midrule
R2 & InfoNCE & MT & 90.92 & 68.54 & 80.28 & 69.38 \\
R3 & D2S label KL & MT & 92.15 & 71.19 & 81.85 & 71.43 \\
R4 & D2S geometry KL & MT & 93.07 & 71.64 & 81.32 & 71.38 \\
R5 & D2S Geo-Q KL & MT & 92.64 & 71.49 & 81.40 & 71.08 \\
R3-S2D & D2S + S2D label KL & MT & 92.79 & 72.31 & 81.91 & \textbf{72.61} \\
\textbf{AGKD} & \textbf{Geo + S2D label} & \textbf{MT} & \textbf{93.38} & \textbf{72.34} & \textbf{82.00} & 72.59 \\
\bottomrule
\end{tabular}}
\end{table}

\noindent\textbf{Effect of multi-temporal training.}
Table~\ref{tab:ablation} isolates the value of multi-temporal sampling under matched training budgets and an identical MT evaluation protocol. Compared with ST training, MT training increases D2S and S2D Recall@1 by 9.53 and 21.24 percentage points (pp) for InfoNCE (R2), and by 5.80 and 20.65 pp for AGKD. These comparisons concern training regimes rather than different test-gallery sizes.

\noindent\textbf{Geometric evidence versus labels.}
Under MT training, label-only ranking distillation (R3) improves D2S Recall@1 by 1.23 pp over R2. Replacing the label-only ranking teacher with the inlier-ratio-based geometry-informed teacher (R4) further improves D2S Recall@1 by 0.92 pp (95\% paired CI: [0.64, 1.21] pp), while reducing S2D Recall@1 by 0.53 pp. More complex geometric-quality fusion (R5) brings no additional D2S benefit.

\noindent\textbf{Asymmetric directional supervision.}
Adding S2D identity-guided distillation to R4 improves all four retrieval metrics. Compared with the bidirectional identity-only baseline R3-S2D, AGKD further improves D2S Recall@1 by approximately 0.6 percentage points under the full multi-temporal protocol, with a 95\% paired confidence interval of [0.29, 0.92] pp, while maintaining comparable performance on the remaining metrics. Additional analyses across individual historical references and Edge-F1-based discrepancy groups are provided in the supplementary material.

\subsection{Geometric Evidence Analysis}
\label{sec:reliability_analysis}

\begin{figure}[t]
    \centering
    \includegraphics[width=\linewidth]{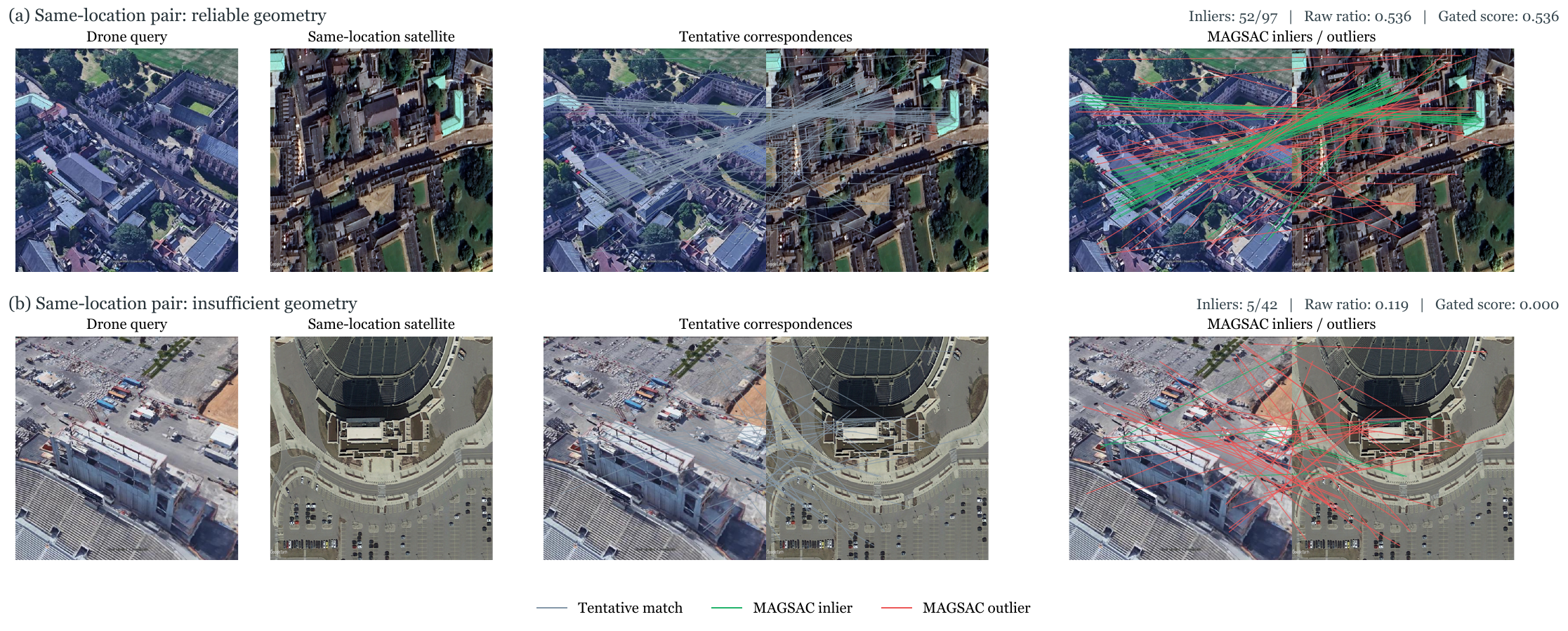}
    \setlength{\abovecaptionskip}{-5pt}
    \caption{Qualitative examples of validity-gated geometric evidence for same-location drone-satellite pairs. (a) A pair with reliable geometric support, yielding 52 inliers among 97 tentative matches (raw inlier ratio 0.536). (b) A pair with insufficient geometric support, yielding 5 inliers among 42 tentative matches (raw inlier ratio 0.119). The second pair is assigned a zero geometry score after validity checking. These examples illustrate that same-location candidates can have different geometric reliability.}
    \label{fig:agkd_geometric_evidence}
\end{figure}

Fig.~\ref{fig:agkd_geometric_evidence} illustrates differences in geometric reliability among same-location drone-satellite pairs. The first pair achieves 52 inliers out of 97 matches, yielding a geometric score of 0.536, while the second obtains only 5 out of 42 and receives a zero score after validity checking. This contrast highlights that geographic identity does not necessarily imply reliable geometric correspondence. Validity gating further prevents weak geometric evidence from introducing unreliable supervision into the ranking process. AGKD exploits such differences to construct reliability-aware ranking targets, providing finer-grained supervision beyond identity labels.
\section{Conclusion}
In this work, we revisit drone-to-satellite cross-view geo-localization from a long-term multi-temporal perspective. To facilitate research on temporal robustness, we introduce LT-1652, a multi-temporal extension of University-1652 spanning 1995--2025, while preserving the standard retrieval formulation. Building upon this benchmark, we propose AGKD, an asymmetric geometric knowledge distillation framework under a \emph{train-time multi-temporal learning, test-time single-image retrieval} paradigm. AGKD integrates geometry-guided D2S ranking with complementary identity-guided S2D supervision to learn discriminative global representations under long-term appearance drift. Extensive experiments demonstrate the effectiveness of multi-temporal learning and asymmetric distillation, achieving 93.38\% and 82.00\% Recall@1 in D2S and S2D retrieval, respectively, without inference-time geometric refinement. We hope that LT-1652 and AGKD will facilitate future research on temporally robust cross-view geo-localization.
\section*{LLM Usage Statement}
In this work, we used OpenAI's ChatGPT to assist with language polishing, expression refinement, and textual organization of the manuscript. This assistance did not involve developing the proposed methodology, conducting experiments, interpreting experimental results, or formulating scientific conclusions. The authors take full responsibility for the research design, data quality control, experimental results, and final manuscript.
{
    \small
    \bibliographystyle{ieeenat_fullname}
    \bibliography{main}
}


\clearpage
\setcounter{page}{1}
\setcounter{section}{0}
\setcounter{subsection}{0}
\setcounter{subsubsection}{0}

\maketitlesupplementary

\startcontents[supp]

\section*{Contents}
\begingroup
\small
\setcounter{tocdepth}{3}
\setlength{\parskip}{0pt}
\printcontents[supp]{}{1}[3]{}
\endgroup

\FloatBarrier

\section{Benchmark Details}
\label{app:benchmark_details}

This section describes the construction of LT-1652, from historical image collection and spatial normalization to data cleaning and duplicate location removal.

\subsection{Historical Imagery Preparation}
\label{app:image_acquisition}

\noindent\textbf{Historical imagery acquisition.}
We extend University-1652~\cite{zheng2020university} with historical satellite images collected through Google Earth Pro~\cite{wuthrich2006google}, spanning 1995--2025. The original satellite image of each location provides a reference for the scene center and geographic coverage. We extract longitude, latitude, altitude, heading, tilt, and range from the gx:FlyTo and LookAt elements in the University-1652 KML files. These values are used to reconstruct the original scene center and viewing configuration in Google Earth Pro.

\begin{figure*}[t]
    \centering
    \includegraphics[width=\textwidth]{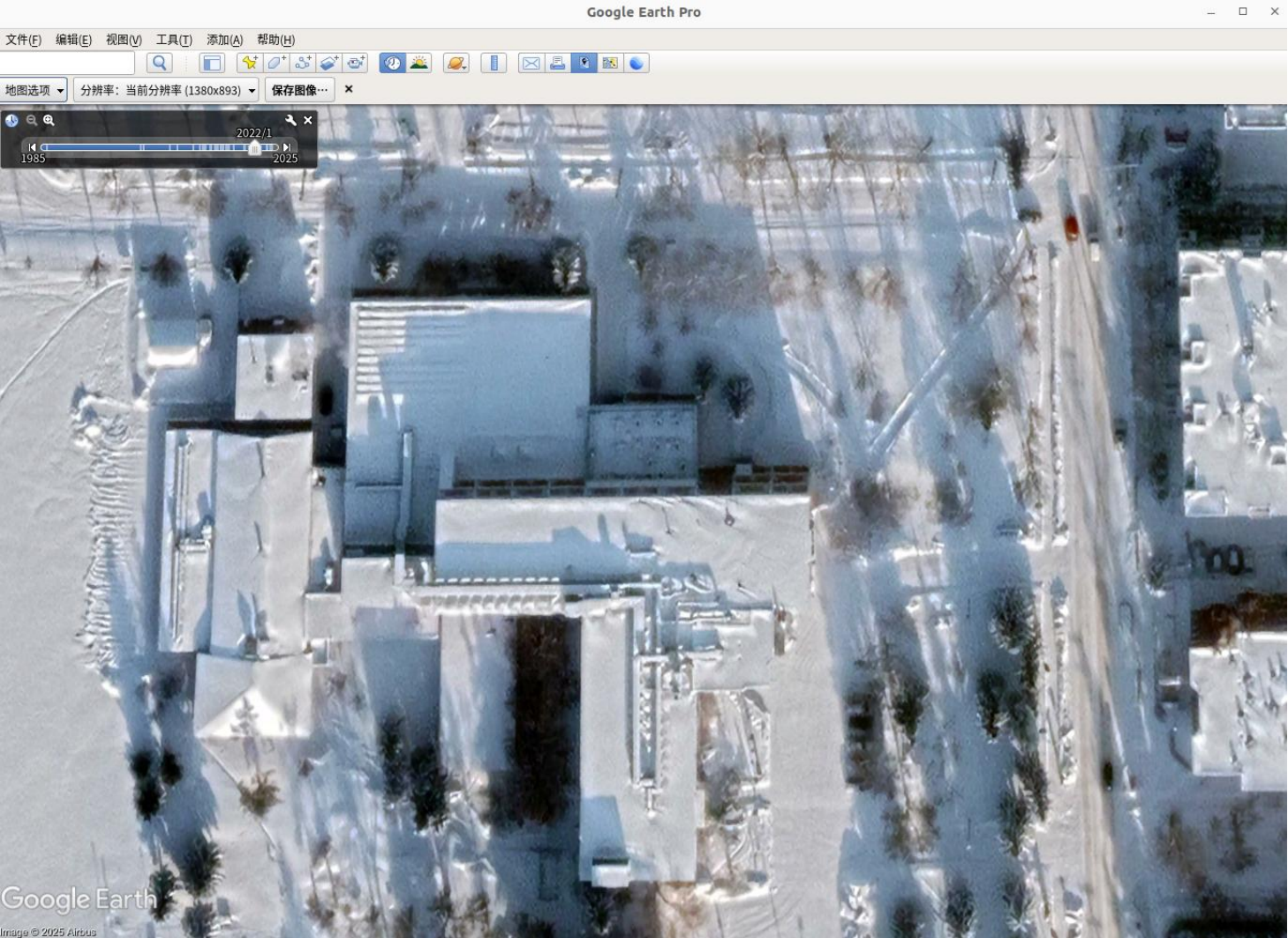}
    \caption{Historical satellite imagery acquisition in Google Earth Pro. For each location, we recover the geographic center, normalize the viewing direction, and collect historical observations with fixed framing and spatial coverage.}
    \label{fig:app_googlepro}
\end{figure*}
\noindent\textbf{Spatial normalization.}
Keeping the geographic center fixed, we adjust the view to an approximately orthographic, top-down perspective (Fig.~\ref{fig:app_googlepro}). We then collect historical observations using a fixed viewport and consistent spatial coverage. All images are cropped consistently and resized to $2197\times1295$ pixels, then resized as needed for each model's input configuration during training and evaluation. This reduces framing differences across historical observations.

\noindent\textbf{Chronological organization.}
Observations at each location are sorted from earliest to latest. Their indices indicate relative order, not exact acquisition dates or elapsed time. Since historical coverage varies by location, the number of observations is not uniform. LT-1652 contains 53,637 satellite images from 1,649 locations, with 10--58 observations per location.

\subsection{Data Cleaning and Duplicate Removal}
\label{app:data_cleaning}

\begin{figure*}[t]
    \centering
    \includegraphics[width=\textwidth]{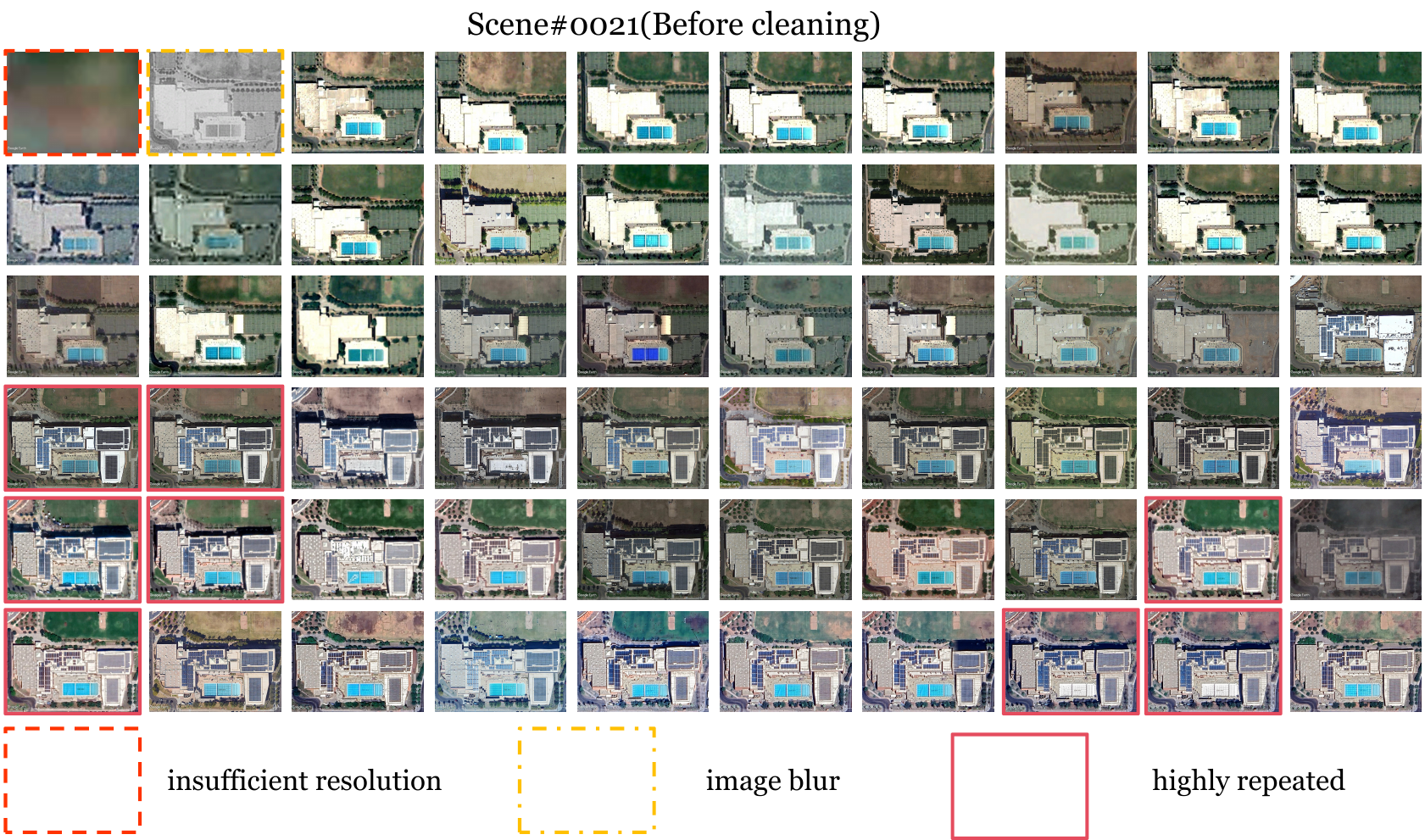}
    \caption{Historical satellite images excluded during cleaning because of insufficient resolution, severe blur, or near-duplicate content.}
    \label{fig:app_cleaning}
\end{figure*}

\noindent\textbf{Historical image filtering.}
We combine automatic filtering and manual inspection to remove low-quality, redundant, or spatially inconsistent observations. To identify near-duplicates, we convert images to grayscale, resize them, and compute 64-bit perceptual hashes. Image pairs with a Hamming distance~\cite{hamming1950error} of at most $5$ are considered highly redundant, and redundant observations are removed. We also discard images with severe blur, insufficient resolution, unrecognizable content, or substantial spatial misalignment. Images obscured by cloud, smoke, or shadow are removed when occlusion exceeds $70\%$ and the main geographic structures can no longer be reliably identified. All retained images are manually checked for recognizable geographic structures and spatial coverage consistent with the reference location. Examples of excluded images appear in Fig.~\ref{fig:app_cleaning}.

\begin{figure*}[t]
    \centering
    \includegraphics[width=\textwidth]{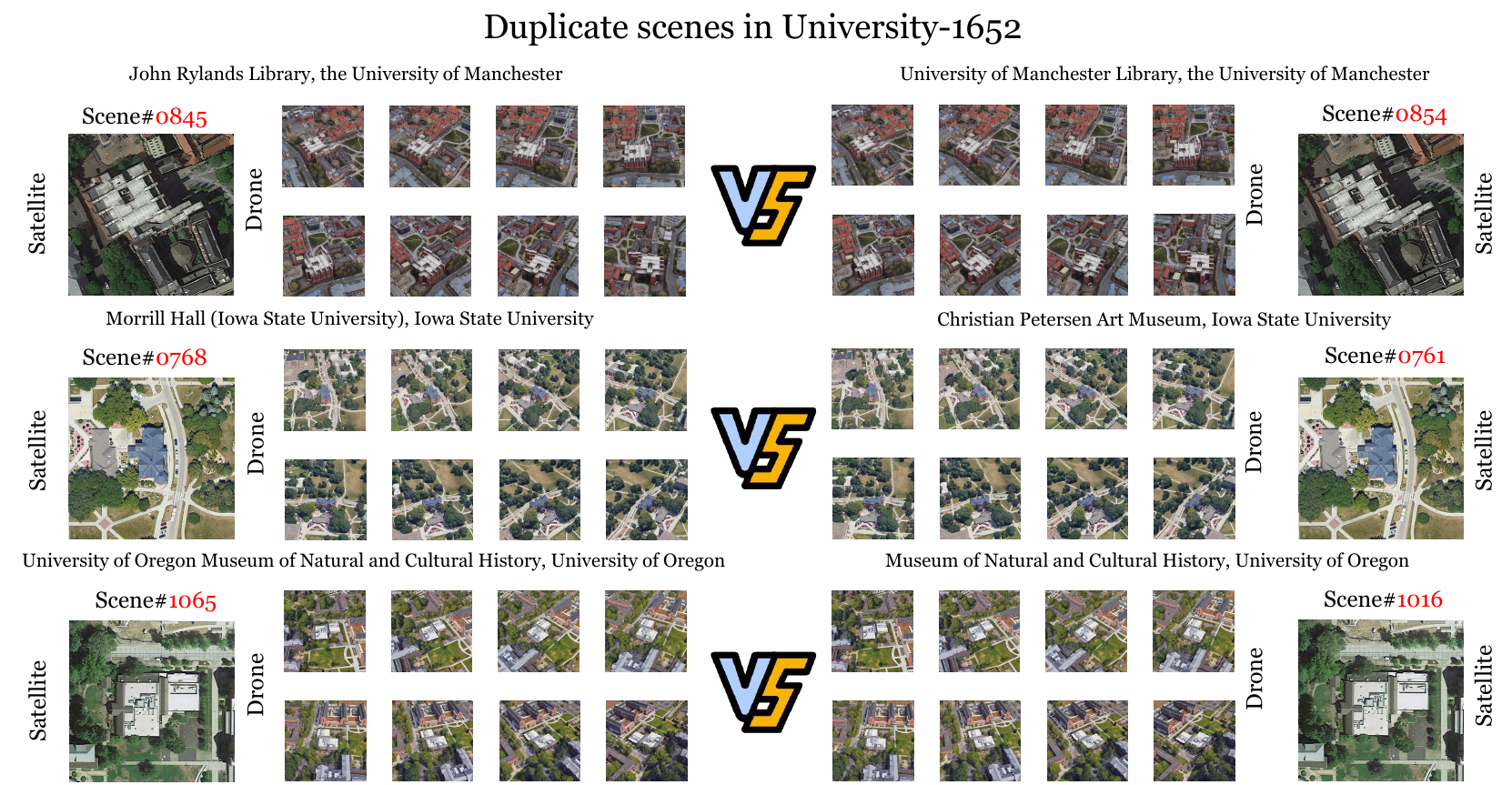}
    \caption{Duplicate locations in University-1652. Each row shows two scene IDs whose satellite and drone images depict nearly identical geographic areas.}
    \label{fig:app_duplicates}
\end{figure*}

\noindent\textbf{Duplicate location removal.}
We also check for duplicate locations in the original University-1652 dataset. Comparing geographic coordinates and visual content reveals three nearly identical pairs: $(0761,0768)$, $(0845,0854)$, and $(1016,1065)$. Despite their different scene IDs, each pair covers essentially the same area (Fig.~\ref{fig:app_duplicates}). For each pair, we retain one location and remove the other along with its drone and satellite images. We preserve the original split assignments of all remaining locations. After cleaning, LT-1652 has 699 training locations, 700 query locations, and 950 satellite gallery locations, including 250 distractors.

\subsection{Structural Consistency Analysis}
\label{app:structural_consistency}

We measure structural consistency across all 1,649 LT-1652 locations using multi-scale structural similarity (MS-SSIM)~\cite{wang2003multiscale} and edge F1-score~\cite{martin2004learning}, complementing the qualitative examples in Fig.~3 of the main paper.

\noindent\textbf{Reference selection.}
For each location, we use the latest observation (the one with the largest chronological index) as the reference and compare every earlier observation against it. The reference itself is excluded from the similarity calculations. As noted above, indices indicate relative order rather than exact acquisition dates.

\noindent\textbf{Scene-level aggregation.}
Let $I_{c,t}$ be the $t$-th chronological satellite observation at location $c$, which has $T_c$ observations. For each similarity measure $m$, the scene-level mean is
\begin{equation}
\bar{s}_{c}^{(m)}
=\frac{1}{T_c-1}
\sum_{t=1}^{T_c-1}
 m\!\left(I_{c,t},I_{c,T_c}\right).
\label{eq:app_scene_mean_similarity}
\end{equation}
Here, $m$ denotes MS-SSIM or edge F1-score. Each location contributes one mean score, regardless of its number of observations. Thus, each distribution contains 1,649 scene-level means rather than pooled image-pair scores.

\noindent\textbf{Statistical results.}
The median scene-level mean scores are $0.275$ for MS-SSIM and $0.698$ for edge F1-score (Fig.~2(b) of the main paper). These values summarize differences in appearance and edge structure between historical observations and the latest reference at each location.

\subsection{Multi-Temporal Retrieval Evaluation Protocol}
\label{app:retrieval_protocol}

\noindent\textbf{Location-level relevance.}
We extend the location-level retrieval protocol of University-1652 to multiple historical satellite observations.

Let $\mathcal{Q}$ and $\mathcal{G}$ be the query and gallery sets. For a query $q_i$ with geographic identity $y_i$, the positive gallery set is
\begin{equation}
\mathcal{P}_{q_i}
=
\{g_j\in\mathcal{G}:y(g_j)=y_i\}.
\label{eq:app_positive_set}
\end{equation}

In drone-to-satellite (D2S) retrieval, all satellite observations from the query location are positives. In satellite-to-drone (S2D) retrieval, each historical satellite observation is a separate query, and all drone images from the corresponding location are positives.

\noindent\textbf{Full-gallery evaluation.}
Evaluation covers 700 query locations and 950 satellite gallery locations, including 250 distractors. For D2S, both single-temporal (ST) and multi-temporal (MT) settings use 37,801 drone queries. Their galleries contain 950 and 30,329 satellite images, respectively. For S2D, ST and MT use 700 and 22,045 satellite queries, respectively. Both share the same gallery of 51,301 drone images.

\noindent\textbf{Similarity ranking.}
Query and gallery descriptors are extracted separately and $\ell_2$-normalized. We compute the similarity matrix as
\begin{equation}
S=F_qF_g^\top,
\label{eq:app_similarity}
\end{equation}
where $F_q$ and $F_g$ are the query and gallery descriptor matrices. Gallery images are ranked by decreasing cosine similarity.

\noindent\textbf{Evaluation metrics.}
Let $N_{\mathrm{valid}}$ be the number of queries with at least one positive gallery image, and let $r_i$ be the one-based rank of the first positive for query $q_i$. Recall@$K$ is
\begin{equation}
\mathrm{Recall}@K
=
\frac{1}{N_{\mathrm{valid}}}
\sum_{i=1}^{N_{\mathrm{valid}}}
\mathbb{I}(r_i\leq K).
\label{eq:app_recall}
\end{equation}

For query $q_i$ with $M_i$ positive gallery entries, let $r_{i,j}$ be the one-based rank of its $j$-th retrieved positive. Average precision is
\begin{equation}
\mathrm{AP}(q_i)
=
\frac{1}{M_i}
\sum_{j=1}^{M_i}
\frac{j}{r_{i,j}}.
\label{eq:app_ap}
\end{equation}

Mean average precision is
\begin{equation}
\mathrm{mAP}
=
\frac{1}{N_{\mathrm{valid}}}
\sum_{i=1}^{N_{\mathrm{valid}}}
\mathrm{AP}(q_i).
\label{eq:app_map}
\end{equation}
All metrics use the full ranked gallery, not just the top-$K$ candidates used for offline teacher construction.

\noindent\textbf{Chronological reference evaluation.}
To assess sensitivity to the choice of historical reference, we evaluate five normalized chronological positions:
\begin{equation}
r\in\{0,0.25,0.5,0.75,1\}.
\label{eq:app_temporal_positions}
\end{equation}

For each location, we select the observation whose normalized chronological rank is closest to $r$. Here, $r=0$ and $r=1$ denote the earliest and latest retained observations. For D2S, each position yields one satellite image per gallery location (950 images), while the 37,801 drone queries remain fixed. For S2D, the selected images from the 700 query locations are queried against the same drone gallery. This protocol compares retrieval performance across historical reference selections under consistent query and gallery settings.

\section{AGKD Implementation Details}
\label{app:agkd_implementation}

This section provides the implementation details of AGKD, including backbone configuration, multi-temporal training, offline geometric teacher construction, and asymmetric ranking distillation.

\subsection{Backbone, Training Configuration, and Multi-Temporal Sampling}
\label{app:training_details}

\noindent\textbf{Backbone and representation.}
We employ a shared DINOv3 ViT-B/16 backbone~\cite{simeoni2025dinov3} initialized from pretrained weights for both drone and satellite images. All input images are resized to $384\times384$ pixels. The backbone produces 768-dimensional global descriptors, which are $\ell_2$-normalized before similarity computation. The backbone remains trainable throughout both training stages. The contrastive objective uses a learnable logit scale initialized with a temperature of $0.07$. Mixed-precision training is enabled.

\noindent\textbf{Two-stage training.}
AGKD follows a two-stage training procedure. The first stage performs multi-temporal identity adaptation using symmetric InfoNCE~\cite{oord2018representation}. It is trained for 10 epochs over 699 geographic locations, with 32 locations per batch and 220 optimizer updates. The adapted encoder is then frozen for offline candidate retrieval and geometric teacher construction. The second-stage student is initialized from the adapted weights and trained for another 10 epochs, with four locations per batch and 1,750 optimizer updates. All multi-temporal second-stage variants share the same adapted initialization, predefined sampling plan, and training budget, enabling controlled comparisons among different ranking supervision strategies.

\noindent\textbf{Optimization settings.}
For the second stage, we use AdamW~\cite{loshchilov2017decoupled} with two parameter groups. The backbone parameters are optimized with a learning rate of $1\times10^{-5}$, while the learnable logit-scale parameter uses $1\times10^{-4}$. The weight decay is set to $0.01$. The learning rate follows a linear warmup and cosine decay schedule, updated after each successful optimizer step. The warmup duration is $0.1$ epoch, corresponding to 17.5 steps before discrete-step evaluation under the second-stage batch configuration. Gradient clipping uses a threshold of $100$. All experiments use random seed $42$.

\noindent\textbf{Multi-temporal sampling.}
Each training batch contains distinct geographic locations, with one drone image and one satellite observation per location. In the multi-temporal setting, satellite observations are sampled from the historical images of the corresponding location across training iterations. Temporal diversity is therefore introduced through sampling rather than explicit multi-temporal feature aggregation. The second-stage variants reuse a fixed sampling plan, including image selections and augmentation decisions. The single-temporal control uses a fixed satellite observation per location under the same location split and training budget.

\noindent\textbf{Image preprocessing and augmentation.}
All images are loaded in RGB format, resized to $384\times384$ using bicubic interpolation~\cite{keys1981cubic}, and normalized using the backbone's input mean and standard deviation. During contrastive training, horizontal flipping is applied with probability $0.5$. The drone and satellite images sampled from the same location share the same flipping decision. No random cropping, color jittering, or random rotation is used. The auxiliary ranking-distillation branches use deterministic preprocessing without random flipping, ensuring that teacher and student candidate images are processed consistently.

\noindent\textbf{Descriptor-only inference.}
At inference time, drone and satellite images are independently encoded into normalized global descriptors. Gallery descriptors are precomputed and cached, and retrieval is performed using cosine similarity without local correspondence matching, geometric reranking, or temporal feature aggregation.

\subsection{Offline Geometric Teacher Construction}
\label{app:geometric_teacher}

\noindent\textbf{Candidate retrieval and correspondence matching.}
We construct the geometric teacher offline using the adapted retrieval encoder from the first training stage. For each training drone query, the frozen encoder retrieves its top-$K=20$ satellite candidates based on global descriptor similarity. For each drone--satellite candidate pair, GIM-LoFTR~\cite{shen2024gim} extracts tentative local correspondences. The matched points are used to estimate a homography from the drone image to the satellite image using OpenCV's USAC\_MAGSAC~\cite{barath2020magsac++} estimator. The reprojection threshold is set to $4$ pixels, with confidence $0.999$ and a maximum of $10{,}000$ iterations. If fewer than four correspondences are available, homography estimation fails, or the estimator returns an invalid result, the pair is assigned invalid geometric evidence.

\noindent\textbf{Homography plausibility.}
To evaluate the geometric plausibility of an estimated homography $H$, we first normalize it in image coordinates. Let $(h_s,w_s)$ and $(h_t,w_t)$ denote the source and target image dimensions, respectively. The normalized transformation is defined as
\begin{equation}
\hat H =
\begin{bmatrix}
1/w_t & 0 & 0\\
0 & 1/h_t & 0\\
0 & 0 & 1
\end{bmatrix}
H
\begin{bmatrix}
w_s & 0 & 0\\
0 & h_s & 0\\
0 & 0 & 1
\end{bmatrix}.
\label{eq:app_normalized_h}
\end{equation}

The homography must have full rank, a non-degenerate determinant, and a bounded condition number:
\begin{equation}
\begin{aligned}
\operatorname{rank}(\hat H)&=3,\\
|\det(\hat H)|&>10^{-10},\\
\operatorname{cond}(\hat H)&<10^4.
\end{aligned}
\label{eq:app_homography_matrix}
\end{equation}

We additionally project the four source image corners into the satellite coordinate system. All projected coordinates must be finite, and the homogeneous projection denominators must maintain the same sign across the four corners to avoid crossing the projective horizon.

The projected quadrilateral must be convex. Let $A_{\mathrm{proj}}$ denote its oriented area and $A_{\mathrm{sat}}$ the satellite image area. The accepted area ratio satisfies
\begin{equation}
0.01<
\frac{A_{\mathrm{proj}}}{A_{\mathrm{sat}}}
<100.
\label{eq:app_area_ratio}
\end{equation}

A homography satisfying all these conditions is considered geometrically plausible.

\noindent\textbf{Validity-gated geometric evidence.}
For a candidate pair $(q,j)$, let $n_{qj}$ be the number of tentative correspondences and $m_{qj}$ the number of MAGSAC inliers. The inlier ratio is
\begin{equation}
r_{qj}^{\mathrm{in}}
=
\frac{m_{qj}}{\max(n_{qj},1)}.
\label{eq:app_inlier_ratio}
\end{equation}

We compute the median reprojection error $e_{qj}$ over the estimated inlier correspondences. The geometric validity indicator is
\begin{equation}
a_{qj}=
\mathbb{I}\left[
\begin{array}{l}
n_{qj}\geq20,\quad m_{qj}\geq8,\\
r_{qj}^{\mathrm{in}}\geq0.15,\\
e_{qj}\leq5,\\
\operatorname{Valid}(H_{qj})
\end{array}
\right],
\label{eq:app_geometry_validity}
\end{equation}
where $\operatorname{Valid}(H_{qj})$ denotes the homography plausibility checks described above. Missing homographies or unavailable inlier reprojection errors result in $a_{qj}=0$.

The final geometric score is defined as
\begin{equation}
g_{qj}=a_{qj}r_{qj}^{\mathrm{in}}.
\label{eq:app_gated_score}
\end{equation}

Thus, geometrically valid candidates receive a continuous score determined by their inlier ratio, while invalid candidates receive zero. The zero score is finite and does not exclude a candidate from the subsequent teacher distribution.

\begin{figure*}[t]
    \centering
    \includegraphics[width=\textwidth]{
        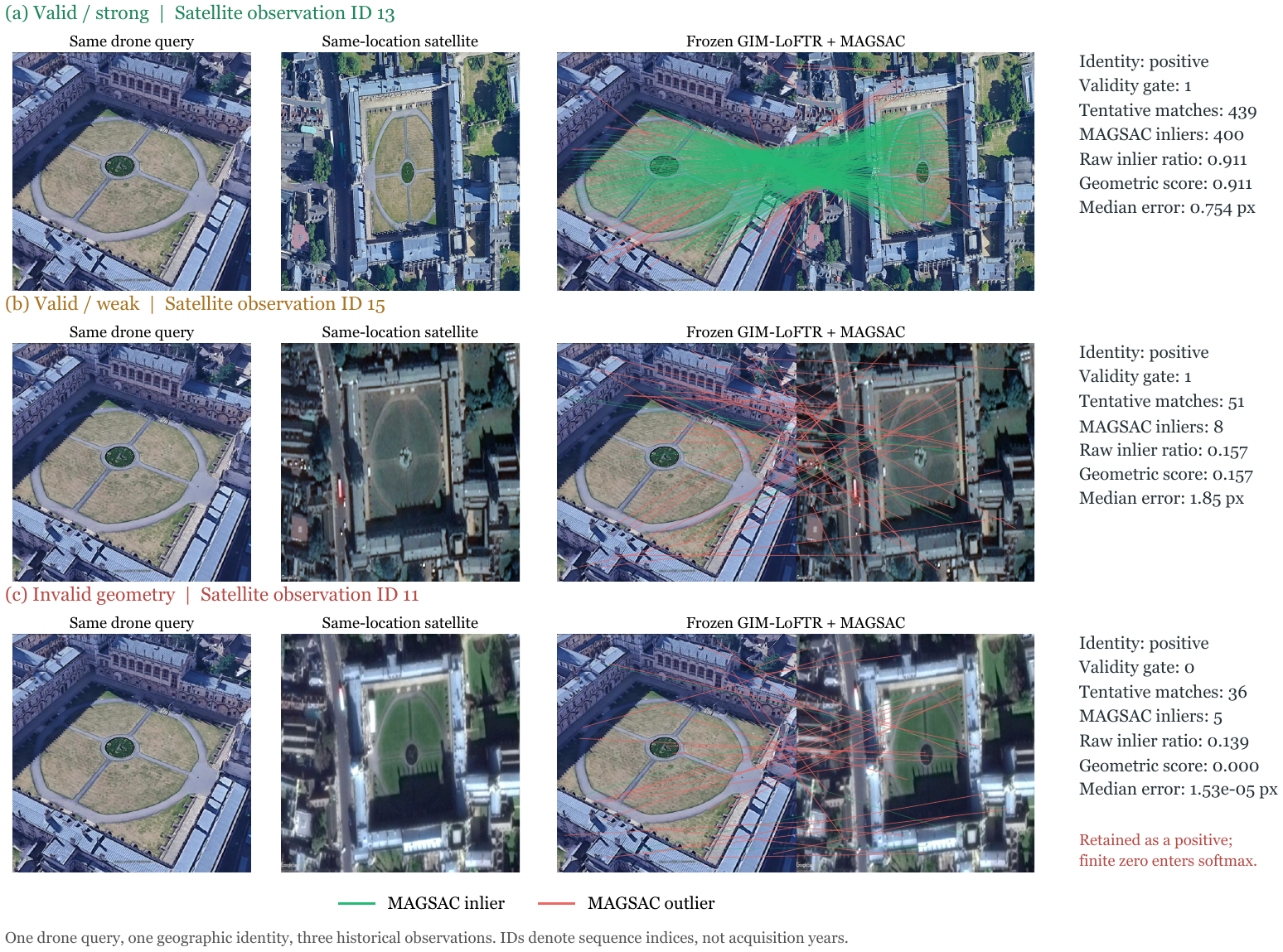}
    \caption{
    Qualitative examples of offline geometric evidence from a single drone query and three same-location historical satellite observations. Green and red lines indicate MAGSAC inliers and
    outliers, respectively. (a) Strong valid geometry with an inlier ratio of $0.911$. (b) Weak but valid geometry with an inlier ratio of $0.157$. (c) Invalid geometry with an inlier ratio of
    $0.139$, yielding a gated geometric score of zero. All three observations remain geographic positives; invalid geometric evidence does not remove an observation from the teacher distribution. Observation IDs indicate sequence indices rather than acquisition years.}
    \label{fig:app_geometric_evidence}
\end{figure*}

\noindent\textbf{Qualitative geometric evidence.}
Figure~\ref{fig:app_geometric_evidence} illustrates the validity-gated geometric scores for three
historical satellite observations of the same geographic location. Although all three observations
are identity-positive, their geometric evidence varies substantially. The validity gate distinguishes
strong and weak valid correspondences from invalid geometry without removing same-location candidates
from the teacher distribution. In particular, a small reprojection error alone does not guarantee valid geometry. The invalid example fails both the minimum inlier-count and inlier-ratio requirements.

\noindent\textbf{Offline teacher caching.}
All candidate retrieval, correspondence matching, homography estimation, and geometric validity checks are performed offline. The resulting candidate lists and geometric scores are cached and remain fixed throughout the second-stage student optimization. No gradients are propagated through the geometric teacher construction process.

\subsection{Asymmetric Bidirectional Distillation}
\label{app:asymmetric_distillation}

This section describes the candidate construction, teacher-target computation, and optimization of the two complementary distillation objectives.

\noindent\textbf{D2S teacher-target construction.}
For each training drone query, we use a fixed top-$K=20$ satellite candidate list retrieved by the first-stage encoder. Candidate identities are used to partition the list into positive and negative subsets. For queries with at least one positive candidate, we first define a uniform distribution over the positives. Geometric preferences are then obtained by applying a softmax to the geometric scores of all positive candidates, with temperature $\tau_g=0.1$. The geometric preference defaults to a uniform distribution when only one positive candidate is retrieved or when all positive candidates have identical geometric scores. We combine the geometric preference with the uniform identity prior using $\beta=0.5$, following Eq. (5) in the main paper. The resulting positive preferences are assigned a total probability mass of $\mu=0.95$, while the remaining $0.05$ is distributed uniformly across negative candidates. If no negative candidates are present, the positive probability mass is set to $1$.

Notably, validity-gated geometric scores of zero remain finite and are retained in the positive softmax. Thus, the validity gate modulates candidate preferences without excluding same-location observations from the teacher distribution. Queries with no retrieved positive candidates are excluded from D2S ranking distillation but remain eligible for the contrastive training objective.

\noindent\textbf{S2D candidate construction.}
For S2D supervision, we first collect the unique satellite observations specified in the predefined second-stage sampling plan. The frozen first-stage encoder is then used to extract descriptors for these satellite observations and all training drone images. For each satellite query, the candidate set comprises all available drone images from the same geographic location and the top-20 most similar drone images from different locations. Negative candidates are selected using the frozen retrieval encoder and remain fixed throughout second-stage training. The candidate lists are cached with fingerprints of the corresponding dataset, retrieval checkpoint, and sampling plan to ensure consistency.

\noindent\textbf{S2D identity teacher.}
Unlike the D2S geometric teacher, the S2D teacher relies solely on geographic identity labels. The positive probability mass is uniformly distributed across all same-location drone candidates, while the negative probability mass is uniformly assigned to the 20 selected different-location candidates. With $\mu=0.95$, each negative candidate receives a target probability of $(1-\mu)/20=0.0025$. This identity-based target provides complementary S2D supervision without requiring geometric correspondence estimation between satellite and drone candidates.

\noindent\textbf{Student ranking distributions.}
For both directions, the shared student encoder computes cosine similarities between each query and its candidate images, which are converted into ranking distributions via a softmax with temperature $\tau_s=0.07$, following Eq. (8) in the main paper. The distillation loss for each direction is computed as $D_{\mathrm{KL}}(P_{\mathrm{teacher}}\parallel Q_{\mathrm{student}})$, summed over the candidate dimension, without additional temperature-squared scaling.

\noindent\textbf{Loss normalization and optimization.}
Let $\mathcal{B}$ denote a training batch, and let $\mathcal{E}_{\mathcal{B}}$ contain the drone queries whose offline D2S candidate lists include at least one positive. The minibatch objective is
\begin{equation}
\begin{aligned}
\mathcal{L}_{\mathrm{batch}}
={}&\mathcal{L}_{\mathrm{TII}}
+\frac{\lambda_G}{|\mathcal{E}_{\mathcal{B}}|}
\sum_{q\in\mathcal{E}_{\mathcal{B}}}
D_{\mathrm{KL}}
\left(P_q^G\parallel Q_{\theta,q}^{D2S}\right)\\
&+\frac{\lambda_Y}{|\mathcal{B}|}
\sum_{u\in\mathcal{B}}
D_{\mathrm{KL}}
\left(P_u^Y\parallel Q_{\theta,u}^{S2D}\right),
\end{aligned}
\label{eq:app_batch_objective}
\end{equation}
where the D2S term is defined as zero when $\mathcal{E}_{\mathcal{B}}$ is empty. We set $\lambda_G=0.2$ and $\lambda_Y=0.1$.

The contrastive objective is the symmetric single-positive InfoNCE loss. Each minibatch contains distinct geographic locations, with one aligned drone--satellite pair per location. The drone-to-satellite and satellite-to-drone cross-entropy losses are averaged with equal weights.

During optimization, the contrastive loss, individual eligible D2S KL losses~\cite{kullback1951information}, and S2D KL losses are backpropagated separately. Their appropriately normalized gradients are accumulated before a single optimizer update. This procedure is equivalent to optimizing Eq.~\eqref{eq:app_batch_objective}.

\section{Additional Experimental Results}
\label{app:additional_results}

\subsection{Cross-Weather Robustness under Single- and Multi-Temporal Training}
\label{app:cross_weather}
\begin{figure*}[t]
    \centering
    \includegraphics[width=\textwidth]{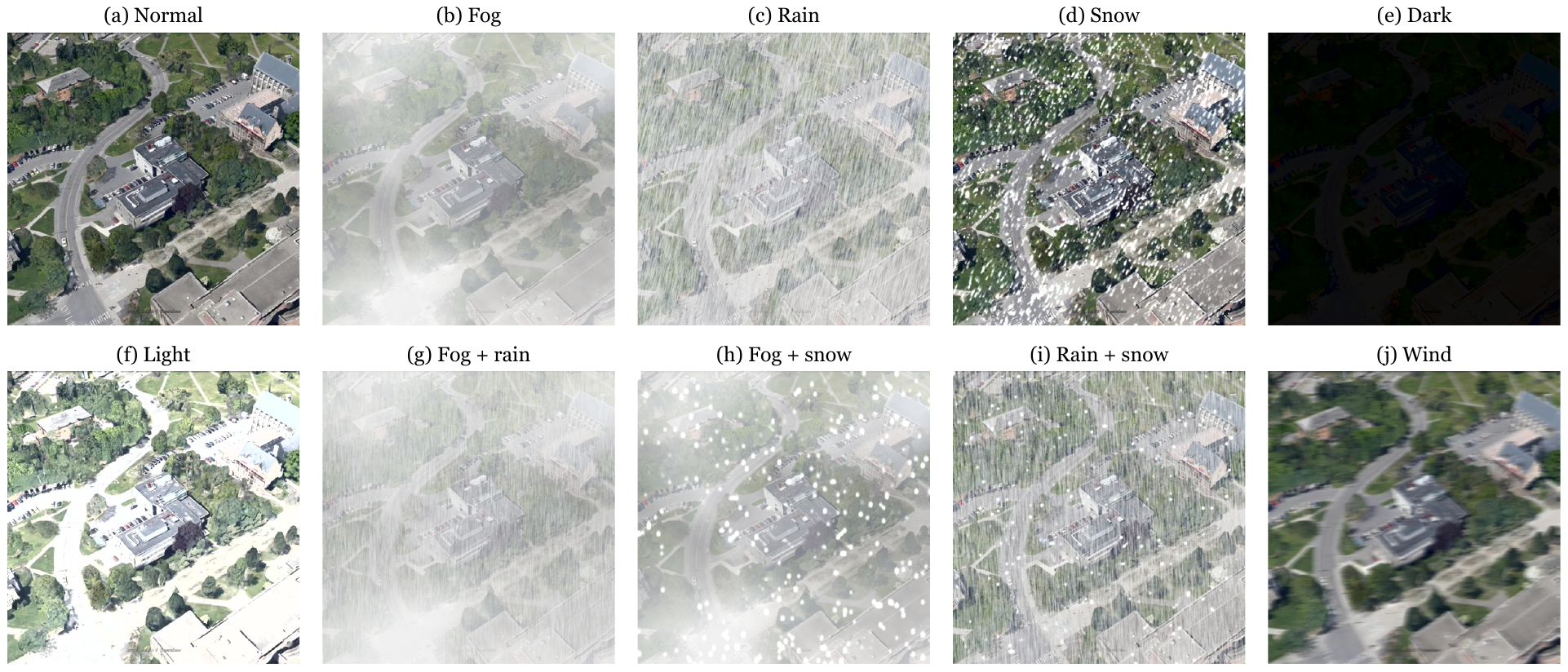}
    \caption{Visualization of ten weather and illumination conditions used in our cross-weather robustness evaluation. All examples are generated from the same drone-view image following the multi-weather perturbation protocol of WeatherPrompt~\cite{wenweatherprompt}. The conditions include normal, fog, rain, snow, darkness, overexposure (light), fog with rain, fog with snow, rain with snow, and wind. Weather perturbations are applied only to drone queries, while the satellite reference gallery remains unchanged.}
    \label{fig:cross_weather_examples}
\end{figure*}

\noindent\textbf{Evaluation protocol.}
Following the multi-weather evaluation setting of WeatherPrompt~\cite{wenweatherprompt}, we evaluate retrieval under ten visual conditions, comprising the unmodified (Normal) view and nine synthetic perturbations: fog, rain, snow, fog+rain, fog+snow, rain+snow, darkness, over-exposure, and wind-induced motion blur. The same drone scene is shown under these conditions in Fig.~\ref{fig:cross_weather_examples}. Only drone-query images are perturbed; the satellite gallery is kept unchanged. We compare checkpoints trained on either the cleaned single-temporal (ST) University-1652 or the multi-temporal (MT) LT-1652 training data, using the same weather-test queries and gallery for each ST/MT pair. Thus, the ST/MT distinction refers to the satellite training observations, not to different weather perturbations at test time. For each method, its ST/MT pair uses a matched training budget and location split, with temporal sampling of satellite observations as the distinguishing training factor.

\noindent\textbf{Quantitative comparison.}
Table~\ref{tab:cross_weather_st_mt} presents the per-weather retrieval results for the ST- and MT-trained models. For a metric $M\in\{\mathrm{R@1},\mathrm{mAP}\}$, we compute the mean across the nine perturbed conditions and its relative gain from ST to MT as
\begin{equation}
\begin{aligned}
\overline{M}_{r} &= \frac{1}{9}\sum_{w=1}^{9} M_{w,r},\quad r\in\{\mathrm{ST},\mathrm{MT}\},\\
\Delta_{\mathrm{rel}}(M) &= \frac{\overline{M}_{\mathrm{MT}}-\overline{M}_{\mathrm{ST}}}{\overline{M}_{\mathrm{ST}}}\times100\%.
\end{aligned}
\label{eq:cross_weather_gain}
\end{equation}
This relative gain is distinct from the absolute difference in percentage points (pp).

\begin{table*}[t]
\centering
\small
\setlength{\tabcolsep}{3.2pt}
\renewcommand{\arraystretch}{1.1}
\providecommand{\STscore}[1]{\textcolor{black!55}{#1}}
\providecommand{\PosDelta}[1]{\textcolor{green!55!black}{+#1}}
\providecommand{\NegDelta}[1]{\textcolor{red!65!black}{#1}}
\caption{Weather robustness on University-1652 (drone-to-satellite retrieval). Only drone queries are perturbed, while the satellite gallery remains fixed. ST and MT denote single-temporal and multi-temporal satellite training, respectively; ST scores are shown in gray and MT scores in black. All retrieval scores are percentages. Bold denotes the highest MT score in each metric column (including displayed-precision ties). Light denotes the over-exposure condition. Mean is the unweighted average over the nine weather conditions; Avg.~$\Delta$ is the average MT--ST difference over the 18 weather-specific metrics, in percentage points (pp).}
\label{tab:cross_weather_st_mt}
\resizebox{\textwidth}{!}{%
\begin{tabular}{@{}ll*{20}{r}r@{}}
\toprule
\multirow{2}{*}{\textbf{Method}} & \multirow{2}{*}{\textbf{Train}} & \multicolumn{2}{c}{\textit{Fog}} & \multicolumn{2}{c}{\textit{Rain}} & \multicolumn{2}{c}{\textit{Snow}} & \multicolumn{2}{c}{\textit{Dark}} & \multicolumn{2}{c}{\textit{Light}} & \multicolumn{2}{c}{\textit{Fog+Rain}} & \multicolumn{2}{c}{\textit{Fog+Snow}} & \multicolumn{2}{c}{\textit{Rain+Snow}} & \multicolumn{2}{c}{\textit{Wind}} & \multicolumn{2}{c}{\textit{Mean}} & \multirow{2}{*}{\textit{Avg.~$\Delta$}} \\
\cmidrule(lr){3-4}\cmidrule(lr){5-6}\cmidrule(lr){7-8}\cmidrule(lr){9-10}\cmidrule(lr){11-12}\cmidrule(lr){13-14}\cmidrule(lr){15-16}\cmidrule(lr){17-18}\cmidrule(lr){19-20}\cmidrule(lr){21-22}
& & R@1 & mAP & R@1 & mAP & R@1 & mAP & R@1 & mAP & R@1 & mAP & R@1 & mAP & R@1 & mAP & R@1 & mAP & R@1 & mAP & R@1 & mAP & \\
\midrule
\multirow{2}{*}{Triplet\_Loss~\cite{zheng2020university}} & \STscore{ST} & \STscore{0.29} & \STscore{2.03} & \STscore{1.13} & \STscore{3.34} & \STscore{1.68} & \STscore{4.13} & \STscore{0.01} & \STscore{0.62} & \STscore{4.95} & \STscore{10.20} & \STscore{0.05} & \STscore{0.74} & \STscore{0.18} & \STscore{0.95} & \STscore{1.00} & \STscore{2.82} & \STscore{13.84} & \STscore{22.43} & \STscore{2.57} & \STscore{5.25} & \STscore{---} \\
 & MT & 30.73 & 41.09 & 27.81 & 36.82 & 10.98 & 17.59 & 3.62 & 7.20 & 38.76 & 49.89 & 11.28 & 18.28 & 1.77 & 4.28 & 13.35 & 20.28 & 61.39 & 70.52 & 22.19 & 29.55 & \PosDelta{21.96} \\
\addlinespace[3pt]
\multirow{2}{*}{FSRA~\cite{dai2021transformer}} & \STscore{ST} & \STscore{22.21} & \STscore{33.05} & \STscore{19.08} & \STscore{28.55} & \STscore{6.29} & \STscore{12.00} & \STscore{7.61} & \STscore{12.82} & \STscore{28.41} & \STscore{39.47} & \STscore{10.73} & \STscore{18.52} & \STscore{2.01} & \STscore{5.34} & \STscore{8.69} & \STscore{15.50} & \STscore{39.99} & \STscore{50.95} & \STscore{16.11} & \STscore{24.02} & \STscore{---} \\
 & MT & 31.46 & 42.04 & 24.03 & 31.55 & 15.45 & 24.24 & 2.43 & 5.02 & 63.86 & 72.88 & 3.36 & 6.47 & 2.20 & 4.91 & 18.97 & 27.39 & \textbf{91.62} & \textbf{94.85} & 28.15 & 34.37 & \PosDelta{11.20} \\
\addlinespace[3pt]
\multirow{2}{*}{RK-Net~\cite{lin2022}} & \STscore{ST} & \STscore{0.37} & \STscore{2.09} & \STscore{0.88} & \STscore{3.63} & \STscore{0.45} & \STscore{2.17} & \STscore{0.12} & \STscore{0.67} & \STscore{5.48} & \STscore{10.71} & \STscore{0.01} & \STscore{0.92} & \STscore{0.02} & \STscore{0.74} & \STscore{0.54} & \STscore{2.34} & \STscore{8.79} & \STscore{15.08} & \STscore{1.85} & \STscore{4.26} & \STscore{---} \\
 & MT & 25.56 & 36.22 & 27.53 & 36.91 & 11.54 & 18.46 & 3.60 & 7.13 & 37.36 & 48.62 & 10.28 & 17.63 & 2.12 & 4.94 & 14.22 & 21.56 & 62.23 & 71.15 & 21.60 & 29.18 & \PosDelta{22.34} \\
\addlinespace[3pt]
\multirow{2}{*}{Sample4Geo~\cite{deuser2023sample4geo}} & \STscore{ST} & \STscore{23.91} & \STscore{33.46} & \STscore{16.37} & \STscore{23.81} & \STscore{10.49} & \STscore{17.58} & \STscore{11.23} & \STscore{17.69} & \STscore{31.80} & \STscore{42.31} & \STscore{5.63} & \STscore{9.90} & \STscore{1.50} & \STscore{3.62} & \STscore{8.98} & \STscore{14.62} & \STscore{38.06} & \STscore{49.03} & \STscore{16.44} & \STscore{23.56} & \STscore{---} \\
 & MT & 87.39 & 91.48 & 53.62 & 62.20 & 25.99 & 37.08 & 33.28 & 40.77 & 65.42 & 73.90 & 44.68 & 53.80 & 7.88 & 14.86 & 24.06 & 34.16 & 82.08 & 87.45 & 47.16 & 55.08 & \PosDelta{31.12} \\
\addlinespace[3pt]
\multirow{2}{*}{SafeNet~\cite{2025A}} & \STscore{ST} & \STscore{35.76} & \STscore{46.15} & \STscore{23.12} & \STscore{30.92} & \STscore{13.92} & \STscore{21.05} & \STscore{13.11} & \STscore{19.60} & \STscore{43.33} & \STscore{53.40} & \STscore{10.58} & \STscore{16.83} & \STscore{2.86} & \STscore{6.01} & \STscore{15.67} & \STscore{22.90} & \STscore{63.32} & \STscore{71.65} & \STscore{24.63} & \STscore{32.06} & \STscore{---} \\
 & MT & 50.90 & 61.26 & 45.71 & 55.75 & 21.68 & 31.06 & 27.42 & 36.32 & 57.00 & 66.70 & 34.57 & 45.13 & 7.34 & 12.58 & 27.25 & 36.75 & 74.55 & 81.61 & 38.49 & 47.46 & \PosDelta{14.63} \\
\addlinespace[3pt]
\multirow{2}{*}{MCCG~\cite{Shen2024MCCG}} & \STscore{ST} & \STscore{90.08} & \STscore{93.86} & \STscore{62.04} & \STscore{71.41} & \STscore{18.08} & \STscore{26.35} & \STscore{11.04} & \STscore{16.42} & \STscore{85.79} & \STscore{90.75} & \STscore{54.31} & \STscore{64.24} & \STscore{7.09} & \STscore{12.03} & \STscore{26.53} & \STscore{36.05} & \STscore{70.69} & \STscore{78.61} & \STscore{47.29} & \STscore{54.41} & \STscore{---} \\
 & MT & 82.56 & 87.96 & 64.05 & 72.70 & 28.13 & 38.06 & 45.89 & 54.31 & \textbf{76.39} & \textbf{83.31} & 63.66 & 72.52 & 16.21 & 23.67 & 38.90 & 49.16 & 76.12 & 83.08 & 54.66 & 62.75 & \PosDelta{7.85} \\
\addlinespace[3pt]
\multirow{2}{*}{MFRGN~\cite{2024MFRGN}} & \STscore{ST} & \STscore{65.11} & \STscore{73.90} & \STscore{44.46} & \STscore{54.70} & \STscore{33.96} & \STscore{44.34} & \STscore{39.85} & \STscore{49.26} & \STscore{58.80} & \STscore{68.47} & \STscore{36.70} & \STscore{47.17} & \STscore{15.01} & \STscore{22.78} & \STscore{30.54} & \STscore{40.34} & \STscore{60.05} & \STscore{69.30} & \STscore{42.72} & \STscore{52.25} & \STscore{---} \\
 & MT & \textbf{88.17} & \textbf{91.79} & 50.39 & 58.73 & 35.11 & 45.16 & 23.80 & 30.03 & 70.88 & 78.03 & 45.72 & 54.59 & 19.85 & 27.72 & 35.09 & 44.41 & 86.05 & 90.26 & 50.56 & 57.86 & \PosDelta{6.72} \\
\addlinespace[3pt]
\multirow{2}{*}{WeatherPrompt~\cite{wenweatherprompt}} & \STscore{ST} & \STscore{78.98} & \STscore{85.44} & \STscore{78.63} & \STscore{85.03} & \STscore{73.73} & \STscore{81.31} & \STscore{64.89} & \STscore{73.58} & \STscore{70.93} & \STscore{79.07} & \STscore{76.69} & \STscore{83.55} & \STscore{68.54} & \STscore{77.09} & \STscore{75.31} & \STscore{82.55} & \STscore{74.99} & \STscore{82.35} & \STscore{73.63} & \STscore{81.11} & \STscore{---} \\
 & MT & 80.75 & 86.05 & \textbf{79.90} & \textbf{85.40} & \textbf{76.45} & \textbf{82.72} & \textbf{68.69} & \textbf{76.03} & 73.58 & 80.51 & \textbf{78.59} & \textbf{84.38} & \textbf{72.42} & \textbf{79.47} & \textbf{77.71} & \textbf{83.69} & 75.78 & 82.22 & \textbf{75.99} & \textbf{82.27} & \PosDelta{1.76} \\
\addlinespace[3pt]
\multirow{2}{*}{\textbf{AGKD (Ours)}} & \STscore{ST} & \STscore{84.03} & \STscore{88.84} & \STscore{58.07} & \STscore{66.74} & \STscore{65.58} & \STscore{74.49} & \STscore{27.36} & \STscore{34.85} & \STscore{77.04} & \STscore{83.39} & \STscore{38.76} & \STscore{48.23} & \STscore{40.92} & \STscore{50.53} & \STscore{54.31} & \STscore{63.41} & \STscore{74.54} & \STscore{81.66} & \STscore{57.85} & \STscore{65.79} & \STscore{---} \\
 & MT & 79.30 & 85.45 & 67.76 & 76.04 & 67.36 & 75.70 & 53.72 & 61.95 & 72.51 & 79.85 & 60.16 & 69.40 & 52.53 & 62.44 & 63.05 & 71.95 & 76.55 & 83.15 & 65.88 & 73.99 & \PosDelta{8.12} \\
\bottomrule
\end{tabular}%
}
\end{table*}
 
\noindent\textbf{Results and discussion.}
Table~\ref{tab:cross_weather_st_mt} presents the cross-weather retrieval performance of nine representative methods under single-temporal (ST) and multi-temporal (MT) training regimes. A particularly important observation is that all nine methods consistently benefit from training on our multi-temporal benchmark dataset, achieving higher mean Recall@1 and mAP across the nine adverse weather conditions. Specifically, the average Recall@1 across all evaluated methods increases from 31.45\% under ST training to 44.96\% under MT training, yielding an absolute improvement of 13.51 percentage points. Similarly, the average mAP increases from 38.08\% to 52.50\%, corresponding to a gain of 14.42 percentage points. These improvements are observed across methods with different architectures and retrieval strategies, suggesting that the benefits of multi-temporal satellite observations are not restricted to a particular model design. Instead, the consistent improvements highlight the value of our multi-temporal benchmark as a broadly applicable training resource for enhancing cross-weather retrieval robustness.

The magnitude of improvement nevertheless varies across methods. Sample4Geo exhibits particularly substantial gains, with its mean Recall@1 and mAP increasing by 30.72 and 31.52 percentage points, respectively. Triplet Loss and RK-Net also achieve considerable improvements, despite their relatively weak ST performance. More competitive baselines, including MCCG, MFRGN, and WeatherPrompt, likewise benefit from MT training, although their improvements are comparatively smaller. Notably, even WeatherPrompt, which already achieves strong weather robustness under ST training, obtains additional improvements of 2.36 and 1.16 percentage points in mean Recall@1 and mAP, respectively. These findings indicate that multi-temporal training can benefit retrieval models across a wide range of baseline performance levels, while the varying gains suggest that different architectures exploit temporal diversity to different extents.

Beyond the general effectiveness of multi-temporal training, AGKD demonstrates competitive cross-weather robustness under both training regimes. Under ST training, AGKD achieves a mean Recall@1 of 57.85\% and mAP of 65.79\%, ranking second overall among the evaluated methods. With MT training, these scores further increase to 65.88\% and 73.99\%, corresponding to improvements of 8.03 and 8.20 percentage points, respectively. The improvements are particularly pronounced under challenging conditions involving complex appearance degradation. For example, AGKD achieves Recall@1 gains of 26.36 points under darkness and 21.40 points under fog+rain, accompanied by mAP gains of 27.10 and 21.17 points, respectively. Improvements are also observed under fog+snow and rain+snow, suggesting that multi-temporal training may improve the model's ability to handle combined weather perturbations. Nevertheless, slight performance reductions under fog and over-exposure indicate that the benefits are not uniform across all conditions.

Compared with MT-trained baselines, AGKD maintains the second-highest mean Recall@1 and mAP, and achieves the second-best results under five adverse conditions: rain, snow, darkness, fog+snow, and rain+snow. Although WeatherPrompt remains the strongest overall method, the performance gap between AGKD and WeatherPrompt narrows from 15.78 to 10.11 points in mean Recall@1 and from 15.32 to 8.28 points in mean mAP when moving from ST to MT training. Furthermore, AGKD does not rely on weather-specific textual cues during retrieval. Taken together, these results provide two complementary insights: our multi-temporal benchmark offers consistent cross-weather performance benefits across diverse retrieval architectures, while AGKD effectively leverages multi-temporal training to achieve competitive robustness, particularly under challenging and compound weather conditions.

\subsection{Geometric Teacher Coverage and Target Analysis}
\label{app:teacher_coverage}

We analyze the offline D2S teacher constructed from the frozen first-stage retrieval model to quantify the coverage and diversity of geometry-guided supervision. The analysis includes 6,421 training drone queries and their retrieved top-$K=20$ satellite candidates.

\begin{table}[t]
\centering
\footnotesize
\setlength{\tabcolsep}{4pt}
\renewcommand{\arraystretch}{1.08}
\caption{Coverage and target-distribution analysis of the offline D2S geometric teacher. Query-level percentages use all 6,421 queries unless otherwise specified. Target-distribution statistics are computed over the 6,251 queries with at least one retrieved positive.}
\label{tab:app_teacher_coverage}
\resizebox{\linewidth}{!}{%
\begin{tabular}{lrr}
\toprule
\textbf{Statistic} & \textbf{Count} & \textbf{Rate / Value} \\
\midrule
\multicolumn{3}{l}{\textit{Positive-candidate coverage}}\\
Offline teacher queries & 6,421 & 100\% \\
No retrieved positive & 170 & 2.65\% \\
Exactly one positive & 136 & 2.12\% \\
At least two positives & 6,115 & 95.23\% \\
Non-uniform geometric preference & 6,026 & 93.85\% \\
\midrule
\multicolumn{3}{l}{\textit{Geometric validity}}\\
Valid geometry, all candidates & -- & 60.41\% \\
Valid geometry, positive candidates & -- & 81.93\% \\
\midrule
\multicolumn{3}{l}{\textit{Teacher-target differences}}\\
Eligible D2S KL queries & 6,251 & 100\% \\
Different geometry / identity targets & 6,026 & 96.40\% \\
Mean $\ell_1$ target distance & -- & 0.34865 \\
Mean $D_{\mathrm{KL}}(P^G\|P^{\mathrm{id}})$ & -- & 0.12092 \\
\bottomrule
\end{tabular}%
}
\end{table}

\noindent\textbf{Geometric supervision coverage.}
As shown in Tab.~\ref{tab:app_teacher_coverage}, 6,115 queries (95.23\%) have at least two same-location satellite candidates in their retrieved top-$K$ lists. Among the 6,421 queries, 6,026 (93.85\%) contain multiple positives with distinct geometric scores, enabling the teacher to assign non-uniform preferences among candidates sharing the same geographic identity. The geometric validity gate accepts 60.41\% of all retrieved candidate pairs and 81.93\% of positive candidate pairs. Invalid candidates are assigned a finite geometric score of zero and remain included in the identity-constrained teacher distribution.

\noindent\textbf{Target-distribution analysis.}
To quantify the contribution of geometric preferences, we compare the geometry-guided D2S target $P^G$ with an identity-only target $P^{\mathrm{id}}$, constructed using the same candidate sets and positive probability mass but with uniform weights across positive candidates. Among the 6,251 queries eligible for D2S distillation, 96.40\% yield geometry-guided targets that differ from their identity-only counterparts. The mean $\ell_1$ distance between the two distributions is 0.34865, while the mean $D_{\mathrm{KL}}(P^G\|P^{\mathrm{id}})$ is 0.12092 nats. These results demonstrate that the geometric teacher provides non-uniform, observation-specific ranking supervision for the vast majority of eligible training queries, rather than simply reverting to uniform identity-based preferences.

\begin{figure*}[t]
    \centering
    \includegraphics[width=\textwidth]{
        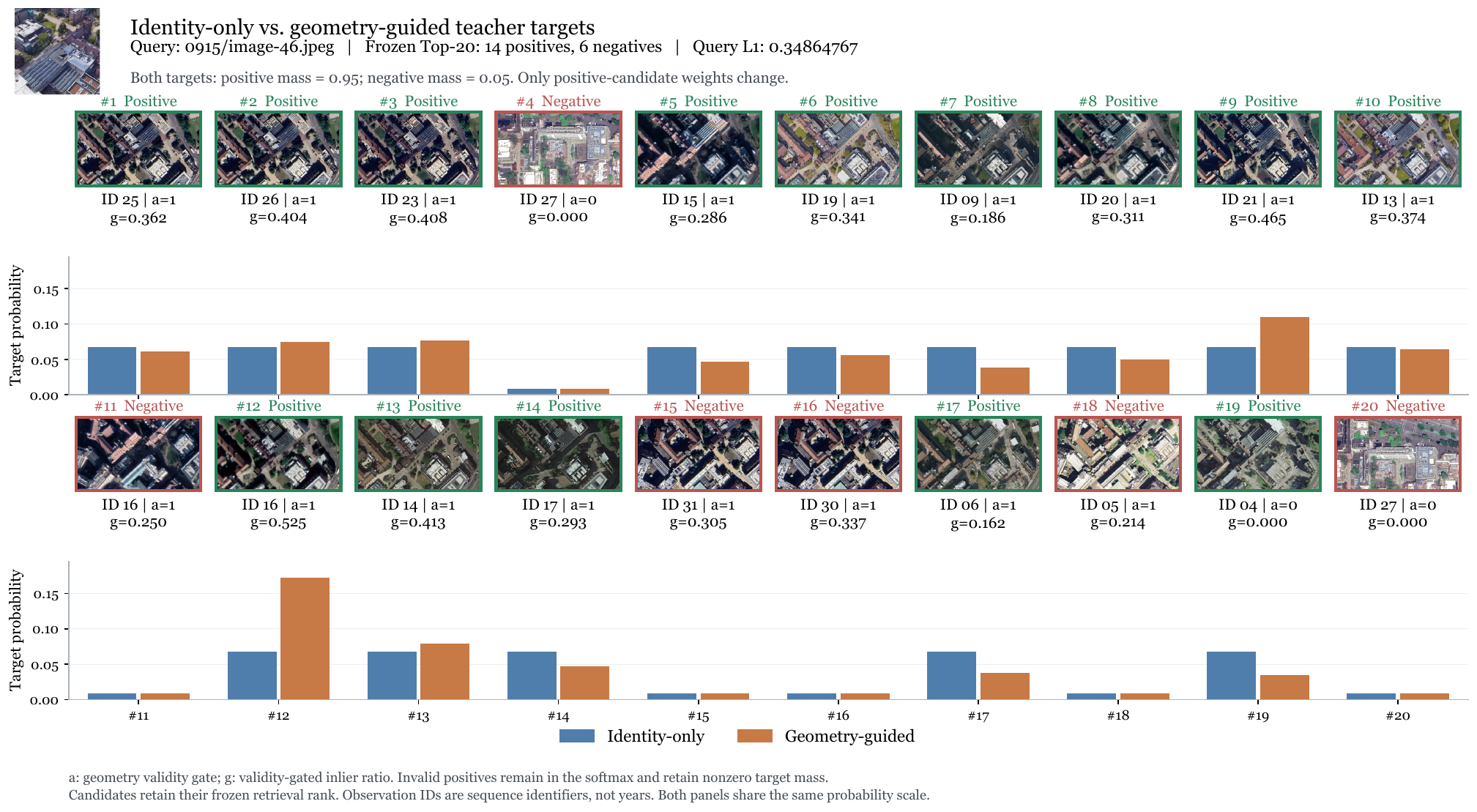}
    \caption{
    Comparison of identity-only and geometry-guided D2S teacher targets for a training drone query.
    The frozen top-20 candidate list contains 14 same-location positives (green borders)
    and six negatives (red borders), shown in retrieval rank order. Blue and orange bars denote identity-only and geometry-guided target probabilities, respectively. Both targets assign a total probability mass of $0.95$ to positives and $0.05$ to negatives. Geometric guidance redistributes probability among positive observations while preserving the uniform negative allocation. Here, $a$ denotes the geometric validity indicator and $g$ the validity-gated inlier
    ratio. Invalid positive candidates retain nonzero target probability. Observation IDs indicate chronological sequence indices rather than acquisition years.}
    \label{fig:app_teacher_target_comparison}
\end{figure*}

\noindent\textbf{Qualitative teacher-target comparison.}
Figure~\ref{fig:app_teacher_target_comparison} illustrates how geometric evidence modifies the
D2S teacher distribution for a representative training query. Both targets preserve the same total probability mass for positive and negative candidates, while geometric guidance redistributes probability among historical observations sharing the same geographic identity. Notably, positive
candidates with invalid geometric evidence retain nonzero target probabilities rather than being excluded from the teacher distribution.

\subsection{Chronological Reference Evaluation}
\label{app:chronological_evaluation}

We provide a detailed comparison of D2S retrieval performance across five normalized chronological positions, complementing Fig.~6 in the main paper. For each position $r\in\{0,0.25,0.5,0.75,1\}$, one historical satellite observation is selected per gallery location according to its relative chronological index. Each evaluation uses the same 37,801 drone queries and a fixed gallery of 950 satellite images, including 250 distractor locations.

\begin{table}[t]
\centering
\small
\renewcommand{\arraystretch}{1.15}
\caption{D2S Recall@1 (\%) across five relative chronological positions using single-observation satellite galleries.}
\label{tab:app_chronological}
\begin{tabular*}{\columnwidth}{@{\extracolsep{\fill}}crrr@{}}
\toprule
$\boldsymbol{r}$ & \textbf{R2} & \textbf{R3} & \textbf{AGKD} \\
\midrule
0    & 32.66 & 34.03 & \textbf{34.56} \\
0.25 & 59.70 & 62.43 & \textbf{63.73} \\
0.50 & 79.24 & 81.47 & \textbf{82.57} \\
0.75 & 76.80 & 79.79 & \textbf{81.19} \\
1.00 & 74.14 & 76.82 & \textbf{77.81} \\
\bottomrule
\end{tabular*}
\end{table}
\noindent\textbf{Performance across historical references.}
As shown in Tab.~\ref{tab:app_chronological}, AGKD consistently outperforms the multi-temporal InfoNCE baseline (R2) and the D2S identity-distillation baseline (R3) across all five chronological positions. Its Recall@1 ranges from 34.56\% at the earliest position to 82.57\% at the middle position. Compared with R3, AGKD achieves improvements ranging from 0.53 to 1.40 percentage points. The non-monotonic performance across positions highlights the influence of historical satellite reference selection on cross-view retrieval.

\subsection{Visual Discrepancy Analysis}
\label{app:visual_discrepancy}

We further examine retrieval performance under different levels of visual discrepancy between historical satellite observations.

\noindent\textbf{Evaluation protocol.}
We use the earliest chronological position ($r=0$) from the single-observation D2S evaluation, with a fixed gallery of 950 satellite images, including 250 distractor locations, shared across all comparisons. For each of the 700 query locations, we compute the edge F1-score between its earliest and latest historical satellite observations. Images are resized to $256\times256$, converted to grayscale, and processed using Canny edge detection with thresholds of $100$ and $200$. Edge correspondence is evaluated with a two-pixel matching tolerance. Based on their edge F1-scores, locations are divided into three approximately equal-sized groups, where lower scores indicate greater visual discrepancy and higher scores indicate less discrepancy. This grouping affects only the evaluated query locations, while the satellite gallery remains unchanged across groups. Recall@1 is computed over all drone queries associated with the locations in each group.

\begin{table}[t]
\centering
\footnotesize
\setlength{\tabcolsep}{4pt}
\renewcommand{\arraystretch}{1.1}
\caption{D2S Recall@1 (\%) at the earliest chronological position ($r=0$), grouped by visual discrepancy between the earliest and latest satellite observations. All groups share the same 950-image gallery. $\Delta$ denotes AGKD minus R3-S2D in percentage points, computed from unrounded results.}
\label{tab:app_visual_discrepancy}
\resizebox{\linewidth}{!}{%
\begin{tabular}{lrrrrr}
\toprule
\textbf{Discrepancy}
& \textbf{Loc.}
& \textbf{R2}
& \textbf{R3-S2D}
& \textbf{AGKD}
& $\boldsymbol{\Delta}$ \\
\midrule
Low    & 234 & 31.11 & 33.50 & 33.39 & $-0.12$ \\
Medium & 233 & 35.80 & 38.44 & 37.94 & $-0.49$ \\
High   & 233 & 31.08 & 32.20 & 32.36 & $+0.15$ \\
\bottomrule
\end{tabular}%
}
\end{table}

\noindent\textbf{Performance across discrepancy levels.}
As shown in Tab.~\ref{tab:app_visual_discrepancy}, both R3-S2D and AGKD outperform the multi-temporal InfoNCE baseline R2 across all three discrepancy groups. AGKD achieves Recall@1 values of 33.39\%, 37.94\%, and 32.36\% in the low-, medium-, and high-discrepancy groups, respectively.

\noindent\textbf{Effect of geometric preferences.}
Compared with the bidirectional identity-only baseline R3-S2D, AGKD yields differences of $-0.12$, $-0.49$, and $+0.15$ percentage points in the low-, medium-, and high-discrepancy groups, respectively. The results indicate comparable performance between the two distillation strategies across discrepancy levels, with a small positive difference for AGKD in the high-discrepancy group.

This analysis complements the chronological evaluation by examining image-based visual differences rather than relative observation order. The edge F1-score serves as a proxy for visual consistency between satellite observations.

\subsection{Location-Macro Evaluation}
\label{app:location_macro}

In the full multi-temporal S2D evaluation, different locations contain different numbers of historical satellite observations. We therefore additionally report location-macro Recall@1, which assigns equal weight to each geographic location.

Let $\mathcal{Q}_c$ denote the satellite queries belonging to location $c$, and let $C=700$ be the number of query locations. Location-macro Recall@1 is defined as
\begin{equation}
\mathrm{R@1}_{\mathrm{macro}}
=
\frac{100}{C}
\sum_{c=1}^{C}
\frac{1}{|\mathcal{Q}_c|}
\sum_{q\in\mathcal{Q}_c}
\mathbb{I}\left[\hat{y}(q)=c\right],
\label{eq:app_macro_recall}
\end{equation}
where $\hat{y}(q)$ is the location identity of the top-ranked retrieved drone image. In contrast, the standard query-micro Recall@1 averages over all 22,045 satellite queries.

\begin{table}[t]
\centering
\footnotesize
\setlength{\tabcolsep}{7pt}
\renewcommand{\arraystretch}{1.1}
\caption{S2D Recall@1 (\%) under the full multi-temporal evaluation protocol. Query-micro averages over individual satellite queries, while location-macro assigns equal weight to each of the 700 query locations.}
\label{tab:app_location_macro}
\begin{tabular}{lcc}
\toprule
\textbf{Method}
& \textbf{Query-micro}
& \textbf{Location-macro} \\
\midrule
R2       & 80.28 & 81.24 \\
R3-S2D   & 81.91 & 82.80 \\
AGKD     & \textbf{82.00} & \textbf{82.84} \\
\bottomrule
\end{tabular}
\end{table}

As shown in Tab.~\ref{tab:app_location_macro}, AGKD achieves the highest S2D Recall@1 under both aggregation schemes, reaching a location-macro Recall@1 of 82.84\%, compared with 82.80\% for R3-S2D and 81.24\% for R2. The improvement is 0.0352 percentage points over R3-S2D based on unrounded results and 1.60 percentage points over R2 based on the displayed values. The consistent method ranking across query-micro and location-macro evaluations indicates that AGKD's relative performance advantage is preserved when each location is assigned equal evaluation weight.

\subsection{Qualitative Retrieval Analysis}
\label{app:qualitative_retrieval}

\begin{figure*}[t]
    \centering
    \includegraphics[width=\textwidth]{
        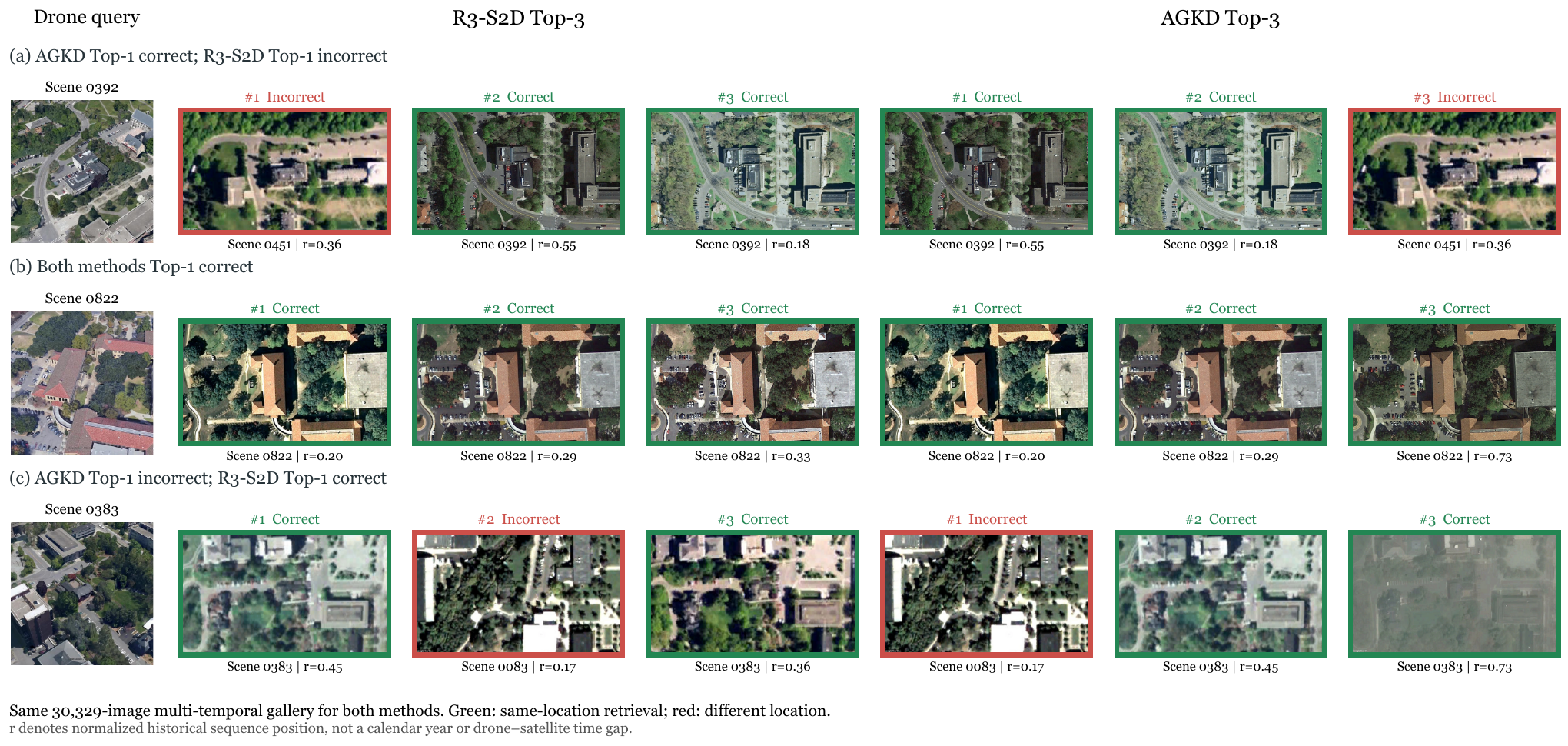}
    \caption{
    Qualitative D2S retrieval comparisons between R3-S2D and AGKD on LT-1652. Each row shows a drone query and the top-3 satellite images retrieved by both methods from the same 30,329-image multi-temporal gallery. Green borders indicate correct geographic identities, while red borders indicate incorrect locations. (a) AGKD retrieves a correct observation at rank 1, whereas R3-S2D ranks an incorrect location first. (b) Both methods retrieve the correct location at rank 1. (c) R3-S2D retrieves a correct observation at rank 1, whereas AGKD ranks an incorrect location first. The normalized historical position $r$ indicates relative observation order, not acquisition year or elapsed time.}
    \label{fig:app_qualitative_retrieval}
\end{figure*}

We further provide qualitative examples of drone-to-satellite retrieval under the full multi-temporal evaluation protocol. Figure~\ref{fig:app_qualitative_retrieval} compares AGKD with the bidirectional identity-only baseline R3-S2D using identical drone queries and the same 30,329-image satellite gallery.

\noindent\textbf{Qualitative observations.}
The examples illustrate different retrieval outcomes under identical query and gallery conditions.
In Fig.~\ref{fig:app_qualitative_retrieval}(a), AGKD promotes a same-location historical observation
to the first rank, while R3-S2D ranks an incorrect-location satellite image first. In Fig.~\ref{fig:app_qualitative_retrieval}(b), both methods successfully retrieve same-location observations. Conversely, in Fig.~\ref{fig:app_qualitative_retrieval}(c), AGKD ranks an incorrect location first, whereas
R3-S2D retrieves a correct observation. These cases illustrate both the potential benefits and the limitations of geometry-guided distillation. They complement the aggregate quantitative results without implying that AGKD improves every individual query.

\section{Further Analysis}
\label{app:further_analysis}

\subsection{Statistical Evaluation and Bootstrap Procedure}
\label{app:bootstrap}

\noindent\textbf{Paired cluster bootstrap.}
We estimate uncertainty using 2,000 paired cluster bootstrap replicates at the location level. For each retrieval direction, the fixed per-query evaluation results are grouped by their 700 ground-truth locations. In each replicate, 700 locations are sampled with replacement, retaining all queries associated with each sampled location. For D2S, each cluster comprises the drone queries of a location, while for S2D, it comprises all historical satellite queries of that location. Locations sampled multiple times contribute their complete query results correspondingly multiple times.

All compared methods share identical sampled location indices within each replicate. Before resampling, we verify exact correspondence of query identities, defined by ground-truth location and query ID, across methods. Any duplicate or mismatched query identities cause the analysis to terminate. The retrieval galleries and rankings remain fixed throughout the bootstrap analysis.

\noindent\textbf{Metric aggregation.}
For model $m$ and location $c$, let $S_{m,c}$ denote the sum of query-level metric values within that location, and let $n_c$ denote its number of queries. The metric in bootstrap replicate $b$ is
\begin{equation}
M_m^{(b)}
=
\frac{
\sum_{\ell=1}^{C}
S_{m,c_\ell^{(b)}}
}{
\sum_{\ell=1}^{C}
n_{c_\ell^{(b)}}
},
\qquad C=700,
\label{eq:app_bootstrap_metric}
\end{equation}
where $c_\ell^{(b)}$ is the location sampled at position $\ell$ in replicate $b$. Location-level resampling preserves within-location dependence, whereas Recall@1 and mAP retain their query-weighted aggregation. In particular, S2D locations with more historical satellite queries contribute proportionally more observations to each replicate; this is distinct from the location-macro metric in Sec.~\ref{app:location_macro}.

\noindent\textbf{Paired confidence intervals.}
For methods $A$ and $B$, the paired difference in replicate $b$ is
\begin{equation}
\Delta^{(b)}
=
M_A^{(b)}-M_B^{(b)}.
\label{eq:app_bootstrap_delta}
\end{equation}

The reported point estimate is the observed full-test-set difference, not the mean of the bootstrap differences. We obtain the 95\% confidence interval from the 2.5th and 97.5th percentiles of the 2,000 paired bootstrap differences. The NumPy random generator is initialized with seed $42$ separately for D2S and S2D. We use percentile intervals without normal-approximation or BCa adjustment. The intervals characterize test-location sampling uncertainty for fixed trained checkpoints and do not quantify training-seed variability. No multiple-comparison correction is applied.

\begin{figure*}[t]
    \centering
    \includegraphics[width=\textwidth]{
        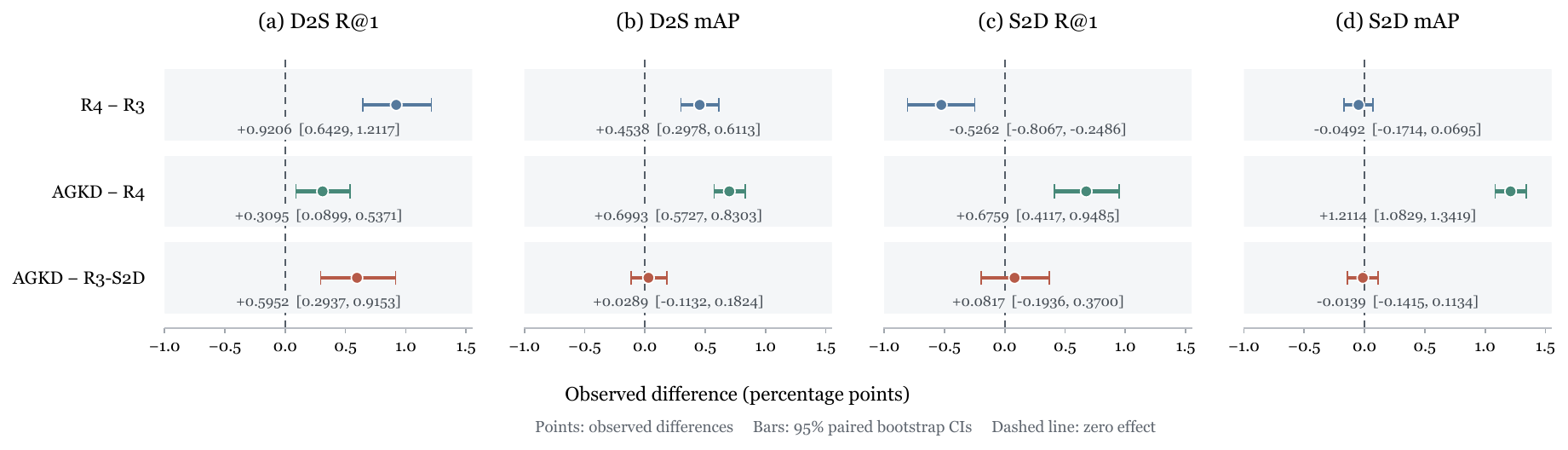}
    \caption{Paired bootstrap comparisons of the main ablation variants on LT-1652. The four panels report differences in (a) D2S Recall@1, (b) D2S mAP, (c) S2D Recall@1, and (d) S2D mAP. Points indicate observed metric differences, and horizontal bars represent 95\% percentile confidence intervals obtained from 2,000 paired location-level bootstrap replicates. All differences are expressed in percentage points. Positive values favor the first method in each comparison. Dashed vertical lines indicate zero difference. No multiple-comparison correction is applied.}
    \label{fig:app_paired_bootstrap}
\end{figure*}

\noindent\textbf{Ablation comparisons.}
Figure~\ref{fig:app_paired_bootstrap} summarizes three paired comparisons across four retrieval metrics. Replacing D2S identity-only supervision with geometric preferences (R4 versus R3) improves D2S Recall@1 and mAP, with confidence intervals entirely above zero, while reducing S2D Recall@1. Adding complementary S2D identity supervision (AGKD versus R4) yields improvements across all four metrics, with confidence intervals excluding zero.

Compared with the bidirectional identity-only baseline R3-S2D, AGKD improves full multi-temporal D2S Recall@1 by 0.5952 percentage points, with a 95\% confidence interval of [0.2937, 0.9153]. For the other three metrics, the observed differences are small and the corresponding confidence intervals include zero. These results indicate a measurable D2S Recall@1 advantage of geometric preferences under the full multi-temporal protocol, while the remaining differences are not clearly distinguishable from zero under the reported bootstrap analysis.

\subsection{Cross-Domain Evaluation Details}
\label{app:cross_domain_details}

\noindent\textbf{Source-domain training protocols.}
We compare single-temporal (ST) and multi-temporal (MT) source-domain training using the same 699 training locations and drone images. In the ST setting, each location is represented by its original University-1652 satellite image, whereas in the MT setting, satellite observations are sampled from the historical imagery of LT-1652 across training iterations. To ensure controlled comparisons, ST training reuses the location batches, drone image selections, and synchronized horizontal-flip decisions from the corresponding MT sampling plan, changing only the satellite image source. Thus, both settings share the same location-neighbor sampling curriculum.

Both settings follow an identical two-stage training budget: 220 optimizer updates with 32 locations per batch for initial adaptation, followed by 1,750 updates with four locations per batch. The ST and MT models are independently adapted in the first stage, with each second-stage model initialized from its corresponding adapted checkpoint. For AGKD, offline geometric evidence and S2D candidate lists are constructed separately using the respective ST or MT adapted encoder. Since ST training includes only one satellite observation per location, its D2S geometric teacher cannot assign non-uniform preferences among same-location satellite observations.

\noindent\textbf{Target-domain evaluation.}
We directly evaluate the source-trained models on SUES200, DenseUAV, and IRVL-328 without target-domain fine-tuning. SUES200 is evaluated at four UAV flight altitudes (150, 200, 250, and 300 meters) in both D2S and S2D directions. Following the evaluation protocol in the main paper, one duplicated location from the scene pair \#0058 and \#0071 is removed. DenseUAV is evaluated in the D2S direction, while IRVL-328 is evaluated in both directions. Recall@1 and mAP are reported for each applicable retrieval direction, yielding 22 evaluation metrics in total.

ST and MT checkpoints are evaluated under identical target-domain query and gallery protocols, with matched preprocessing and verified evaluation configurations. Queries without positive gallery matches are consistently excluded, and their coverage is recorded. All evaluations use global descriptors and cosine-similarity ranking, without inference-time local geometric verification.

\noindent\textbf{Average transfer improvement.}
For each method, the average transfer improvement is computed as the arithmetic mean of the MT-minus-ST differences over all 22 metrics:
\begin{equation}
\mathrm{Avg.}\,\Delta
=
\frac{1}{22}
\sum_{k=1}^{22}
\left(
M_k^{\mathrm{MT}}-M_k^{\mathrm{ST}}
\right),
\label{eq:app_cross_domain_delta}
\end{equation}
where all metrics are expressed in percentage points. Each metric receives equal weight, irrespective of the number of queries in its corresponding target-domain evaluation.

\section{Computational Cost and Efficiency}
\label{app:efficiency}

\subsection{Computational Pipeline and Inference Efficiency}
\label{app:computational_pipeline}

\noindent\textbf{Offline geometric teacher construction.}
AGKD decouples geometric correspondence analysis from retrieval inference. Following first-stage multi-temporal adaptation, the frozen retrieval encoder extracts global descriptors and retrieves the top-$K=20$ satellite candidates for each training drone query. Each candidate pair is processed by GIM-LoFTR to extract local correspondences, followed by a single MAGSAC-based homography estimation and geometric validity verification. The resulting validity-gated inlier ratios serve as geometric teacher scores. All correspondence matching, homography estimation, and geometric verification are performed offline, with candidate lists and teacher scores cached and reused during second-stage training. No gradients are propagated through the geometric estimation procedure.

\noindent\textbf{Second-stage distillation.}
The second-stage optimization combines symmetric InfoNCE with D2S geometry-guided and S2D identity-guided ranking losses. For D2S, the student is trained using fixed top-$K$ satellite candidate sets, while for S2D, each satellite query is paired with all same-location drone positives and the top-20 most similar negatives selected by the frozen first-stage encoder. Both directional distillation losses are computed from global descriptor similarities. The teacher distributions and candidate sets remain fixed throughout second-stage training, eliminating the need for repeated local correspondence matching or geometric estimation.

\noindent\textbf{Descriptor-only inference.}
At inference time, AGKD requires only the shared DINOv3 ViT-B/16 encoder, which independently maps each drone or satellite image to a 768-dimensional, $\ell_2$-normalized global descriptor. Gallery descriptors can be precomputed and cached, allowing each query to be retrieved through cosine-similarity ranking against the cached gallery descriptors. Neither GIM-LoFTR nor MAGSAC is involved in inference, and AGKD requires neither geometric reranking nor joint processing of multiple historical satellite observations. Thus, the geometric teacher incurs an offline training cost without introducing additional geometric verification into the deployed retrieval pipeline.

\begin{table}[t]
\centering
\footnotesize
\setlength{\tabcolsep}{5pt}
\renewcommand{\arraystretch}{1.1}
\caption{Computational stages of AGKD. Geometric correspondence estimation is restricted to offline teacher construction, while inference uses global descriptors only.}
\label{tab:app_computational_stages}
\begin{tabular}{lll}
\toprule
\textbf{Stage} & \textbf{Main computation} & \textbf{Geometry} \\
\midrule
Stage 1 & Multi-temporal InfoNCE & No \\
Teacher & GIM-LoFTR + MAGSAC & Offline \\
Stage 2 & InfoNCE + ranking KL & Cached \\
Inference & Descriptor retrieval & No \\
\bottomrule
\end{tabular}
\end{table}

\subsection{Quantitative Computational Cost}
\label{app:quantitative_efficiency}

We report the measured cost of offline geometric evidence construction and descriptor-only retrieval. The two measurements correspond to different execution stages and are reported separately.

\noindent\textbf{Offline geometric evidence construction.}
The offline geometric evidence construction loop processes 6,421 training drone queries and 128,420 drone--satellite candidate pairs, with $K=20$ candidates per query. The recorded execution time is $5{,}235.62$ seconds ($87.26$ minutes), including query encoding, top-$K$ candidate retrieval, GIM-LoFTR correspondence matching, MAGSAC estimation, image processing within the loop, and result serialization. This measurement excludes initial model loading, construction of the first-stage satellite descriptor gallery, and subsequent teacher projection operations. Thus, the reported time reflects the main geometric evidence construction loop rather than the complete end-to-end teacher preparation pipeline.

\noindent\textbf{Inference measurement protocol.}
Descriptor-only inference is benchmarked on a single NVIDIA GeForce RTX 4090 D GPU using PyTorch 2.10.0 with CUDA 12.8, at an input resolution of $384\times384$ and a batch size of one. For each retrieval direction, we select the first query from the corresponding evaluation protocol and measure each operation over 100 repetitions after 20 warmup iterations, with CUDA synchronization performed before and after timing. We report the median latency across repetitions. The complete query pipeline includes image loading, decoding, preprocessing, GPU transfer, descriptor extraction, similarity computation, and full-gallery ranking. For both retrieval directions, gallery descriptors are precomputed and kept resident on the GPU, with gallery feature extraction excluded from the reported query latencies.

\begin{table}[t]
\centering
\footnotesize
\setlength{\tabcolsep}{5pt}
\renewcommand{\arraystretch}{1.12}
\caption{Descriptor-only inference latency on a single RTX 4090 D GPU. Values are median milliseconds over 100 repetitions of one fixed query per direction, following 20 warmup iterations. The complete pipeline includes image I/O, preprocessing, encoding, similarity computation, and full-gallery ranking. Gallery encoding is excluded.}
\label{tab:app_inference_latency}
\begin{tabular}{lcc}
\toprule
\textbf{Operation}
& \textbf{D2S (ms)}
& \textbf{S2D (ms)} \\
\midrule
Query encoding
& 3.277 & 3.170 \\
Similarity + full ranking
& 0.145 & 0.213 \\
\midrule
Complete query pipeline
& \textbf{5.945}
& \textbf{15.230} \\
5th--95th percentile
& 5.839--6.021
& 14.507--15.554 \\
\bottomrule
\end{tabular}
\end{table}

\noindent\textbf{Retrieval efficiency.}
As shown in Tab.~\ref{tab:app_inference_latency}, the median complete-query latency is $5.945$ ms for D2S retrieval against 30,329 satellite descriptors and $15.230$ ms for S2D retrieval against 51,301 drone descriptors. With query tensors already preprocessed and transferred to the GPU, descriptor encoding takes $3.277$ ms for D2S and $3.170$ ms for S2D, while similarity computation and full-gallery ranking require only $0.145$ ms and $0.213$ ms, respectively. Complete-query latency additionally includes file I/O and preprocessing and may be influenced by operating-system caching. These measurements reflect repeated execution of a fixed query rather than average latency across the full test set. Neither GIM-LoFTR nor MAGSAC is invoked during retrieval inference, as all additional geometric computation required by AGKD is confined to offline teacher construction.

\section{Limitations}
\label{app:limitations}

\noindent\textbf{Benchmark coverage.}
Although LT-1652 substantially expands the temporal coverage of University-1652, historical satellite imagery remains unevenly distributed across locations, with 10 to 58 retained observations per location depending on imagery availability and quality. While historical observations are chronologically ordered, reliable per-image acquisition dates are unavailable. Consequently, the chronological reference evaluation relies on relative observation positions rather than measured temporal intervals, precluding quantitative analysis of retrieval performance as a function of elapsed time between observations. Despite fixed-center acquisition and standardized cropping, minor spatial misalignments and variations in imaging conditions may persist. Furthermore, LT-1652 extends satellite observations while retaining the original drone imagery, leaving temporal variation on the drone side explicitly unmodeled.

\noindent\textbf{Geometric supervision.}
AGKD derives geometric preferences from GIM-LoFTR correspondences and MAGSAC-based homography estimation. The reliability of this evidence depends on local correspondence quality, which may be affected by substantial scene changes, viewpoint differences, and limited visual overlap. The identity-constrained teacher retains same-location candidates even when their geometric evidence fails validity checks, preserving location-level supervision while leveraging valid geometric evidence to distinguish historical observations. As shown in the additional evaluations, the incremental benefits of geometric preferences vary across retrieval protocols, and improvements in full multi-temporal retrieval do not necessarily translate into consistent gains for every individual historical reference.

\noindent\textbf{Computational cost.}
The geometric teacher introduces additional offline preparation cost through local correspondence matching and homography estimation for retrieved training candidates, compared with contrastive retrieval training alone. However, geometric evidence is computed once and cached for subsequent distillation. At inference time, AGKD relies exclusively on descriptor-based retrieval, without local matching, homography estimation, or temporal feature aggregation.

\end{document}